\documentclass[final,5p,times,twocolumn]{elsarticle}

\usepackage{amssymb}
\usepackage{amsmath}
\usepackage{dblfloatfix}
\usepackage{array}
\usepackage{tabularx}
\usepackage{booktabs}
\usepackage{ragged2e}

\usepackage{makecell}
\usepackage{multirow}

\usepackage[table]{xcolor}
\usepackage{booktabs}
\usepackage{makecell}

\journal{Aerospace Science and Technology }

\begin{document}

\begin{frontmatter}



\title{Aircraft Conceptual Design Chat (ACDC): An Agentic GraphRAG Framework Bridging Requirements and Design} 


\author[kaist]{Jinsu Ra}
\author[hanyang]{Sunwoong Yang\corref{cor1}}
\author[ccs,narnia]{Namwoo Kang\corref{cor1}}
\cortext[cor1]{Corresponding authors:
\begin{tabular}[t]{@{}l@{}}
sunwoongy@hanyang.ac.kr (S. Yang)\\
nwkang@kaist.ac.kr (N. Kang)
\end{tabular}}

\affiliation[kaist]{organization={Division of Future Vehicle, KAIST}, 
            addressline={291 Daehak-ro, Yuseong-gu }, 
            city={Daejeon},
            postcode={34141}, 
            country={Republic of Korea}}
\affiliation[hanyang]{organization={Department of Mechanical Engineering, Hanyang University}, 
            addressline={55 Hanyangdaehak-ro, Sangnok-gu }, 
            city={Ansan-si },
            postcode={15588}, 
            country={Republic of Korea}}
\affiliation[ccs]{organization={Department of Mechanical Engineering, KAIST}, 
            addressline={291 Daehak-ro, Yuseong-gu }, 
            city={Daejeon},
            postcode={34141}, 
            country={Republic of Korea}}
\affiliation[narnia]{organization={NARNIA LABS}, 
            addressline={193 Munji-ro, Yuseong-gu }, 
            city={Daejeon},
            postcode={34051}, 
            country={Republic of Korea}}

\begin{abstract}
Aircraft conceptual design requires deriving a consistent set of design variables from partly qualitative stakeholder requirements. Existing sizing and multidisciplinary design frameworks generally assume that this derivation is complete, leaving the process insufficiently structured and difficult to trace. This study presents a large language model (LLM) multi-agent framework employing the house of quality (HoQ) to explicitly assess requirement-to-design relationships and prioritize design decisions. The framework integrates an aircraft reference library and engineering knowledge retrieved from a knowledge graph (KG) to sequentially determine quantitative design variables. An anonymized leave-one-out cross-validation protocol with aircraft-family exclusion is adopted to mitigate information leakage without requiring control over LLM pretraining. Evaluations cover in-distribution (ID) business jets, commercial and military transports, and out-of-distribution (OOD) unmanned aircraft. Under ID conditions, the framework achieves a median prediction error of 9.6\%, outperforming Raymer based methods and remaining competitive with the data driven method. Under OOD conditions, the framework achieves a median prediction error of 43\%, compared with 102\% for the data driven method. Its relative advantages become more apparent when suitable reference aircraft are scarce or underlying design relationships differ. Ablation studies highlight the complementary roles of individual components, with the HoQ supporting prediction completeness and KG retrieval enhancing engineering design reasoning. Evaluations using commercial LLMs demonstrate applicability across different models. The framework establishes a systematic, traceable, and repeatable design procedure for translating stakeholder requirements into aircraft design specifications with reduced reliance on manual engineering effort.
 
\end{abstract}




\end{frontmatter}



\section{ Introduction}
\label{Intro}
Conceptual design is the earliest and most schematic stage of the overall aircraft design process. At this stage, customer requirements and operational objectives are translated into preliminary aircraft configurations and engineering characteristics. Nevertheless, decisions made at this stage largely determine the overall characteristics and limitations of an aircraft, making effective decision making particularly important. Because conceptual design involves many implicit and experience based decisions, it relies heavily on designers’ expertise. Consequently, inexperienced designers or insufficient communication among team members may lead to inappropriate or suboptimal design outcomes. Moreover, if such tacit knowledge is not effectively transferred, it may be lost over time. Conventional aircraft sizing methods generally assume that design requirements and parameters have already been established, providing limited support for the preceding requirement interpretation process.
Quality function deployment (QFD) provides a systematic approach to translating customer requirements into engineering characteristics. Its central tool, the house of quality (HoQ), organizes the relationships between customer requirements and engineering characteristics into a matrix, supporting the identification and prioritization of important design variables. However, establishing these relationships requires domain knowledge and engineering judgment, making the process dependent on designers' expertise.
To address these challenges, this study proposes an LLM based agent framework that integrates a domain specific knowledge graph into the aircraft conceptual design process. The framework sequentially constructs a house of quality (HoQ) matrix to evaluate relationships between customer requirements and engineering characteristics and determine the relative importance of design variables. Each agent in the framework utilizes a knowledge graph (KG) for retrieval augmented generation (RAG), enabling it to incorporate both individual pieces of information and the relationships among them. Based on customer requirements, the framework ultimately generates aircraft design variables through sequential design decisions supported by retrieved engineering knowledge.
The present study formalizes and systematically integrates the design philosophy, knowledge processing workflow, and agent procedures into a comprehensive framework for aircraft conceptual design. The proposed framework is further validated through a systematic evaluation of the resulting aircraft design outcomes, examining its ability to support consistent and knowledge informed design decisions.
\\
\\
Our contributions:

\begin{enumerate}
\item \textbf{Systematic design decisions from requirements}
While the conventional HoQ provides a systematic means of assessing and prioritizing relationships between requirements and design variables, it relies heavily on manual engineering effort to evaluate these relationships and determine quantitative design variables. The proposed framework addresses this limitation by integrating the HoQ with a knowledge graph that provides relevant domain knowledge, enabling a more systematic and efficient transition from requirements to quantitative design decisions while improving the reliability, traceability, and reproducibility of the design process.

\item \textbf{Evaluating LLMs in engineering without retraining.}
A systematic methodology is developed to construct a structured aircraft library from heterogeneous data sources, combining automated data standardization with human verification to reduce manual processing effort and support consistent reference retrieval. 
Unlike conventional design methods, pretrained LLMs may reproduce known aircraft specifications rather than derive design variables from given requirements. This presents a fundamental challenge in evaluating their design capabilities when the pretraining data cannot be accessed or controlled. To address this challenge, an anonymized LOOCV protocol is established that combines target identity anonymization with aircraft-family exclusion during reference retrieval. By restricting opportunities for memorized specification recall and reference data leakage, the protocol enables a more rigorous assessment of requirement-driven design capabilities without requiring control over LLM pretraining.

\item \textbf{Understanding the complementary roles of reference data and engineering knowledge in design.}
The proposed framework exhibits a dependence on the availability and relevance of reference aircraft, consistent with the characteristics of conventional human-led HoQ practices. Comparisons with established design methods reveal that the relative benefit of incorporating engineering knowledge becomes more apparent when closely matched reference aircraft are scarce or underlying design relationships differ. These findings, supported by ablation studies and evaluations across different LLMs, provide empirical insight into the complementary roles of reference data, structured design relationships, and engineering knowledge in aircraft conceptual design.
\end{enumerate}

The remainder of this paper is organized as follows. Section~\ref{sec:RelatedWork} reviews the relevant background in aircraft conceptual design, HoQ, LLM based systems, RAG, and recent aerospace applications of LLMs. Section~\ref{sec:framework} describes the proposed framework, including the HoQ guided agent architecture, aircraft reference library, KG construction, GraphRAG procedures, and the CAD and report interface. Section~\ref{Benchmark} presents the benchmark design, anonymized LOOCV protocol, and evaluation metrics. Section~\ref{sec:baseline} introduces the competing baseline methodologies and evaluates the accuracy and consistency of the proposed framework under ID and OOD conditions. Section~\ref{sec:ablation} examines the contributions of individual agents and knowledge retrieval architectures through ablation studies. Section~\ref{sec:commercial} evaluates the effectiveness of the framework with commercial LLMs. Section~\ref{sec:discus} discusses the observed performance across different design regimes, the influence of historical design context, the effectiveness of the framework across LLMs, and the limitations of the present study. Finally, Section~\ref{sec:con} summarizes the main findings and contributions.

\section{Background and Related Work}
\label{sec:RelatedWork}

\subsection{Aircraft Conceptual Design}
Aircraft conceptual design is the earliest stage of aircraft development, in which operational requirements are translated into initial specifications, configurations, and aircraft design variables. Previous studies in this field have largely followed two research directions.

The first direction develops design methodologies tailored to a specific aircraft class or propulsion architecture. Examples include high Mach aircraft design frameworks incorporating CFD based aerodynamic surrogates and combined cycle engine models \cite{zhao2026conceptual}, BWB UAV design methods combining modified empirical sizing relations with CFD analysis \cite{panagiotou2018conceptual}, and eVTOL sizing methods introducing detailed electric propulsion models or mission based iterative mass estimation \cite{lee2024novel},\cite{ugwueze2022mission}. Similarly, hybrid-electric turboprop studies have integrated gas turbine performance models with dynamic programming to evaluate propulsion architectures across different mission conditions \cite{hang2026mission}. These studies improve the fidelity of design analysis and enable more detailed evaluation of specific aircraft configurations, but are generally developed for predefined aircraft types, propulsion systems, and mission profiles.

The second direction focuses on integrating and optimizing the overall design process. Open-source design pipelines \cite{sethi2022low}, the multi-fidelity ADEMAO environment  \cite{karpuk2022}, and the modular LAMBDA framework \cite{hosseini2024} integrate sizing, geometry, disciplinary analyses, optimization, and validation within reusable computational architectures. Multidisciplinary optimization has also been investigated to coordinate aircraft performance and stability analyses under multiple design constraints. For example, Champasak et al. \cite{champasak2022reliability} developed a reliability based optimization framework for fixed wing UAV conceptual design, accounting for uncertainties in aerodynamic coefficients and empirical weight estimation. These approaches improve the integration and optimization of aircraft conceptual design across multiple disciplines.

Despite these advances, both research directions have established comprehensive downstream aircraft design workflows encompassing sizing, multidisciplinary analysis, optimization, and automated geometry generation. However, these processes generally begin with predefined design inputs, variables, and constraints. \cite{demarco2020}. Comparatively less attention has been given to the preceding task of interpreting sparse and partly qualitative stakeholder requirements and determining their implications for aircraft design. Recent advances in LLMs provide new opportunities to address this previously challenging upstream task. Accordingly, the present study translates stakeholder requirements into a traceable and prioritized set of aircraft design variables, providing a structured layer that complements existing sizing and multidisciplinary design tools.

\subsection{The House of Quality}

The house of quality (HoQ), a central tool of quality function deployment (QFD), provides a structured means of translating customer requirements into measurable engineering characteristics.

\begin{figure*}[!b]
\centering
\includegraphics[width=0.98\linewidth]{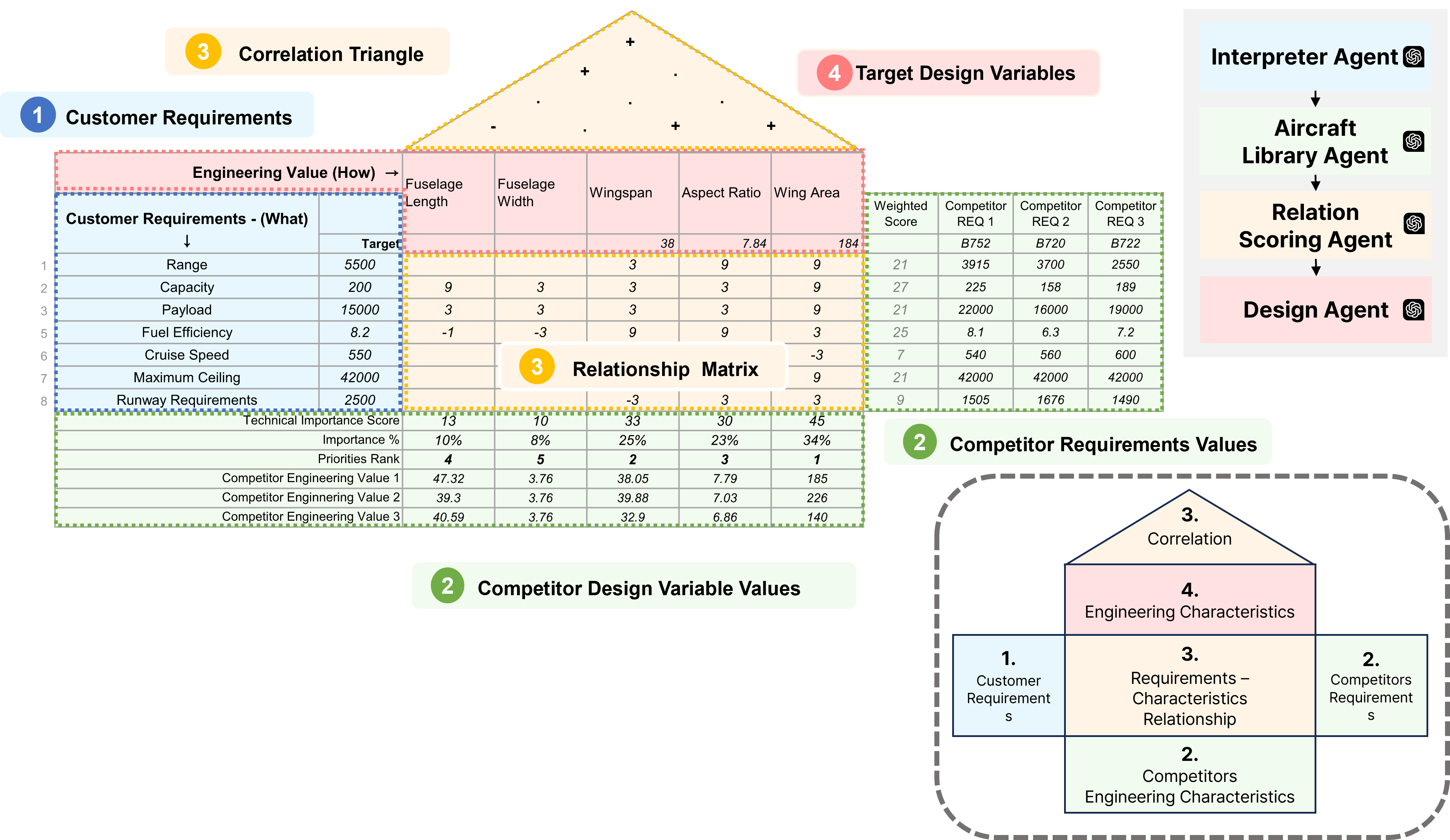}
\caption{\textbf{House of Quality (HoQ) Construction Process for Aircraft Conceptual Design.} (1) Customer requirements and their target values are specified. (2) Competitor aircraft with similar requirements are retrieved, and their requirement values and corresponding design variable values are populated in the HoQ. (3) Relationships between customer requirements and target design variables are evaluated using scores of 0, 1, 3, and 9, representing no, weak, moderate, and strong relationships, respectively, with positive and negative signs indicating direct and inverse relationships. (4) The signed relationship scores are aggregated for each target design variable, and the variables are prioritized in descending order of their absolute aggregated scores to determine the design sequence.} \label{fig1}
\end{figure*}

As illustrated in Figure~\ref{fig1}, the HoQ consists of four main regions. The first contains the target values of the customer requirements. The second contains the corresponding requirement values and engineering data of comparable existing products. The third evaluates the relationships between customer requirements and engineering characteristics and also represents correlations among the engineering characteristics. The fourth contains the engineering characteristics and their resulting priorities and target values.

The relationship matrix uses the conventional QFD scores of 9, 3, and 1 to represent strong, moderate, and weak relationships, respectively. Positive and negative signs indicate the direction of each relationship. The importance of each engineering characteristic is then calculated from its relationships with the customer requirements while accounting for the relative importance of those requirements.

\textit{Wang et al.} \cite{wang2021qfd} applied a similar HoQ structure to aircraft conceptual design by linking mission requirements, such as range, cruise Mach number, field length, and payload, to aerodynamic, propulsion, and weight characteristics. The proposed framework adapts this process for automated requirement interpretation and design variable generation. Accordingly, in this study, the conventional QFD terms customer requirement (CR) and engineering characteristic (EC) are referred to as requirement and design variable, respectively. Requirement value and design variable value denote their corresponding numerical values.

\subsection{Overview of LLM-Based System Architectures}

Recent LLM based systems have evolved from passive prompt-response systems toward architectures capable of goal directed reasoning and interaction with external environments. LLM agents integrate external tools, memory, and task specific decision-making mechanisms, enabling task decomposition, specialized roles, and coordination among agents during problem solving \cite{guo2024}.

Agentic LLMs extend these capabilities through adaptive task planning, selecting subsequent actions based on intermediate results and evolving task states rather than following a fixed workflow. As emphasized by \textit{Sapkota et al.} \cite{sapkota2026}, agentic behavior is not inherently tied to multi-agent architectures and may also arise within an individual agent.

In parallel, RAG addresses the limitations of parametric knowledge, which may be incomplete, outdated, or insufficiently reliable in specialized domains. By incorporating external knowledge during inference, RAG enables access to domain specific information without modifying the underlying model \cite{gupta2024}. Conventional Vector-based RAG (VectorRAG) retrieves relevant text chunks through embedding similarity and incorporates them into the LLM context to support reasoning.

However, VectorRAG does not explicitly preserve relationships among concepts distributed across different chunks. This limitation is particularly important in engineering domains, where problem solving often depends on interconnected concepts, rules, and constraints. \textit{Zhang et al.} \cite{zhang2025} note that conventional VectorRAG may fail to recover intermediate concepts required for multi-step reasoning and lose contextual relationships through document fragmentation. Graph-based RAG (GraphRAG) addresses these limitations by organizing and retrieving knowledge through graph structures.

GraphRAG commonly leverages KGs, which represent knowledge through interconnected entities and relations, typically expressed as $(entity, relation, entity)$ triples \cite{pan2024}. KGs complement the language understanding and generalization capabilities of LLMs by providing explicit and interpretable domain knowledge. \textit{Pan et al.} classify their integration into KG--enhanced LLMs, LLM--augmented KGs, and synergized LLM--KG systems \cite{pan2024}. Within RAG architectures, KGs enable retrieval beyond local semantic similarity by following explicit relational connections.

While GraphRAG enriches the relational structure of retrieval, the retrieval process itself may still follow a predefined workflow. Agentic RAG integrates retrieval into the agent's reasoning process, enabling adaptive query formulation, evidence evaluation, and iterative knowledge retrieval \cite{singh2025}. When combined with GraphRAG, these capabilities facilitate iterative evidence gathering and multi-step reasoning across interconnected domain knowledge.

\subsection{LLM Application in Aerospace Engineering}
Recent studies have extended LLM applications in aerospace engineering from technical document assistance to aerodynamic optimization and aircraft conceptual design. \textit{Da Cruz Silva et al.}\cite{dacruz2025} evaluated zero-shot prompting, in-context prompting, and RAG using the expert curated AeroEngQA benchmark, demonstrating the potential of LLMs for aerospace technical question answering and limited multi-hop reasoning. Similarly, \textit{Zheng et al.}\cite{zheng2025} proposed AeroRAG to support the retrieval and compliance assessment of civil aircraft requirements against technical standards. However, these studies primarily addressed document retrieval and verification rather than aircraft design variable decision making.

Domain specific applications have also been developed for airfoil and UAV design problems. AirfoilRAG \cite{fan2026} combined a customized airfoil database with AI prediction models to support aerodynamic knowledge discovery, while a UAV oriented RAG study investigated RAG supported reasoning. More recently, AirfoilAgent \cite{fan2026agent} employed multiple LLM agents, aerodynamic knowledge, and XFOIL in a closed loop airfoil optimization process. \textit{Lee et al.} \cite{lee2025aero} also translated natural language commands into executable OpenAeroStruct optimization workflows. These studies demonstrate the potential of LLMs to interact with engineering tools, but their applications have largely focused on modifying predefined wing design variables in response to user prompts, rather than determining a broader set of aircraft design variables from design requirements.

LLMs have also been applied to aircraft conceptual design problems. A mission driven UAV framework used RAG to translate natural language mission requirements into literature data based design variables and assessed preliminary feasibility through CAD, CFD, and 6-DoF simulations \cite{mahfoudhi2026}. However, the study considered only a single design case and also focused primarily on wing layout. Its evaluation was limited to comparisons with an LLM-only baseline and reductions in the resulting design ranges, rather than validation against independently established feasible aircraft data. Another early application extended LLM use to overall aircraft conceptual design by interpreting natural language design requirements and adjusting a predefined set of 27 design variables, with the resulting values subsequently integrated with conventional engineering analysis tools \cite{tong2025}. However, the design process relied primarily on prompt engineering without an explicit reference, making the basis of individual design decisions difficult to trace or verify. In addition, both studies depended heavily on engineer defined procedures and manually specified engineering logic across multiple stages of the design process, particularly in the selection, adjustment, and downstream evaluation of design variables.

Despite this progress, existing studies either focus on technical information support, automate predefined analysis workflows, or generate design variables through implicit prompt based mappings. They generally do not explicitly represent the relationships between individual stakeholder requirements and aircraft design variables, nor do they consistently support the resulting design decisions with traceable reference aircraft data. The present study addresses this gap by introducing a RAG framework structured around the HoQ, which converts customer requirements into sequential and auditable aircraft design decisions.

\section{The Framework}
\label{sec:framework}

\subsection{Architecture and Agent Design}
\label{sec:arch}

LLMs are well suited to interpreting unstructured information and converting it into structured representations, facilitating downstream computational processes that require consistent and machine readable inputs. However, transmitting sensitive engineering data or internal technical documents through external networks may raise security and data governance concerns. The proposed framework therefore employs a local LLM to retain control over data handling and reduce dependence on external services. Among available local models, gpt-oss-20b was selected~\cite{openai2025} for its practical balance between reasoning capability, hardware requirements, and long-context support.

Despite these advantages, general purpose LLMs remain limited in producing precise numerical estimates, maintaining consistency across design variables, and grounding successive decisions in engineering evidence. Moreover, aircraft conceptual design involves heterogeneous reasoning tasks with distinct objectives, knowledge requirements, and decision criteria. The proposed framework therefore adopts a multi-agent architecture in which specialized agents perform task-specific reasoning with controlled information inputs, rather than relying on the LLM as a monolithic end-to-end predictor.

\begin{figure*}[!b]
\centering
\includegraphics[width=0.98\linewidth]{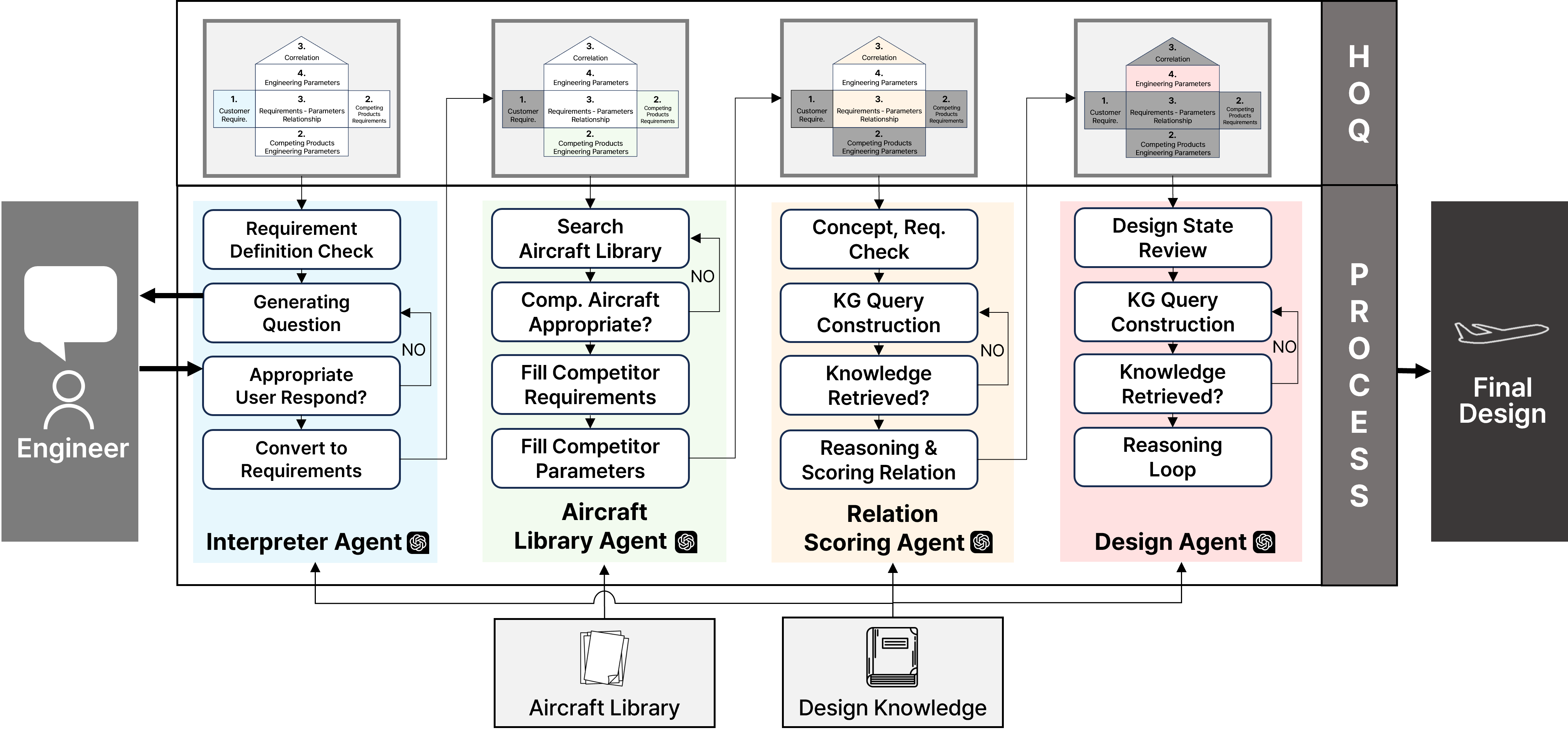}
\caption{Overall workflow of the proposed multi-agent aircraft conceptual design framework. Four specialized agents sequentially perform requirement interpretation, reference aircraft retrieval, requirement–to-design relationship evaluation, and design varibale estimation. Each agent operates within the corresponding stage of the HoQ structure illustrated in Figure~\ref{fig1}, utilizing an aircraft library and domain-specific design knowledge to support the conceptual design process. The detailed workflows of the Relation Scoring Agent and Design Agent, including their knowledge retrieval and utilization processes, are illustrated in Figure~\ref{fig4}.}\label{fig2}
\end{figure*}

The effectiveness of such a multi-agent architecture depends on how individual agent responsibilities and information dependencies are defined. The HoQ provides a systematic basis for this organization by explicitly linking customer requirements, competitive benchmarking, requirement-to-design relationships, and design targets. Accordingly, the proposed framework follows the HoQ construction process, assigning four dedicated agents to requirement interpretation, competitor identification, requirement-to-design relationship assessment, and design variable determination. Each agent's inputs and responsibilities correspond to a specific region of the HoQ, preserving an explicit information path from customer requirements to design variable values. The overall architecture and information flow are illustrated in Figure~\ref{fig2}.

The input requirements, summarized in Table~\ref{tab:reqschema}, comprise two free text fields describing the aircraft concept and type, and five numerical fields specifying capacity, cruise speed, payload, range, and service ceiling. The ten design variables listed in Table~\ref{tab:design_variables} represent higher level aircraft characteristics rather than detailed wing parameters such as lift coefficient, taper ratio, twist, and dihedral. These variables are more readily interpretable by non-expert users, can be directly transferred to a parametric CAD representation, and preserve a clear distinction between customer requirements and design variables.

\begin{table}[t]
\centering
\small
\caption{Requirement schema and example.}
\label{tab:reqschema}

\begin{tabularx}{\columnwidth}{ll>{\raggedleft\arraybackslash}X}
\toprule
\textbf{Requirement field} & \textbf{Type} & \textbf{Example} \\
\midrule
Concept
& text
& {\justifying\noindent A general passenger aircraft that can open transpacific routes between midsize cities.\par} \\

Aircraft Type
& text
& long range \\

Maximum Capacity
& integer
& 180 (PAX)\\

Cruise Speed [mph]
& integer
& 600 mph \\

Maximum Payload [lb]
& integer
& 4300 lb \\

Range [nmi]
& integer
& 5500 nmi \\

Service Ceiling [ft]
& integer
& 45000 ft \\
\bottomrule
\end{tabularx}

\end{table}

\begin{table}[t]
\small
\caption{Aircraft design variables considered.}
\label{tab:design_variables}
\begin{tabularx}{\columnwidth}{lXc}
\toprule
\textbf{Class} & \textbf{Design variable}\\
\midrule
Fuselage
    & Length \\
    & Height \\
    & Fuselage Width \\
\addlinespace

Wing
    & Wing Span \\
    & Wing Area \\
    & Aspect Ratio \\
    & Sweep Angle \\
\addlinespace

Propulsion
    & Total Static Thrust \\
    & Number of Engines \\
\addlinespace

Weight
    & Maximum Takeoff Weight (MTOW) \\
\bottomrule
\end{tabularx}
\end{table}

\begin{figure}[!b]
\centering
\includegraphics[width=0.98\linewidth]{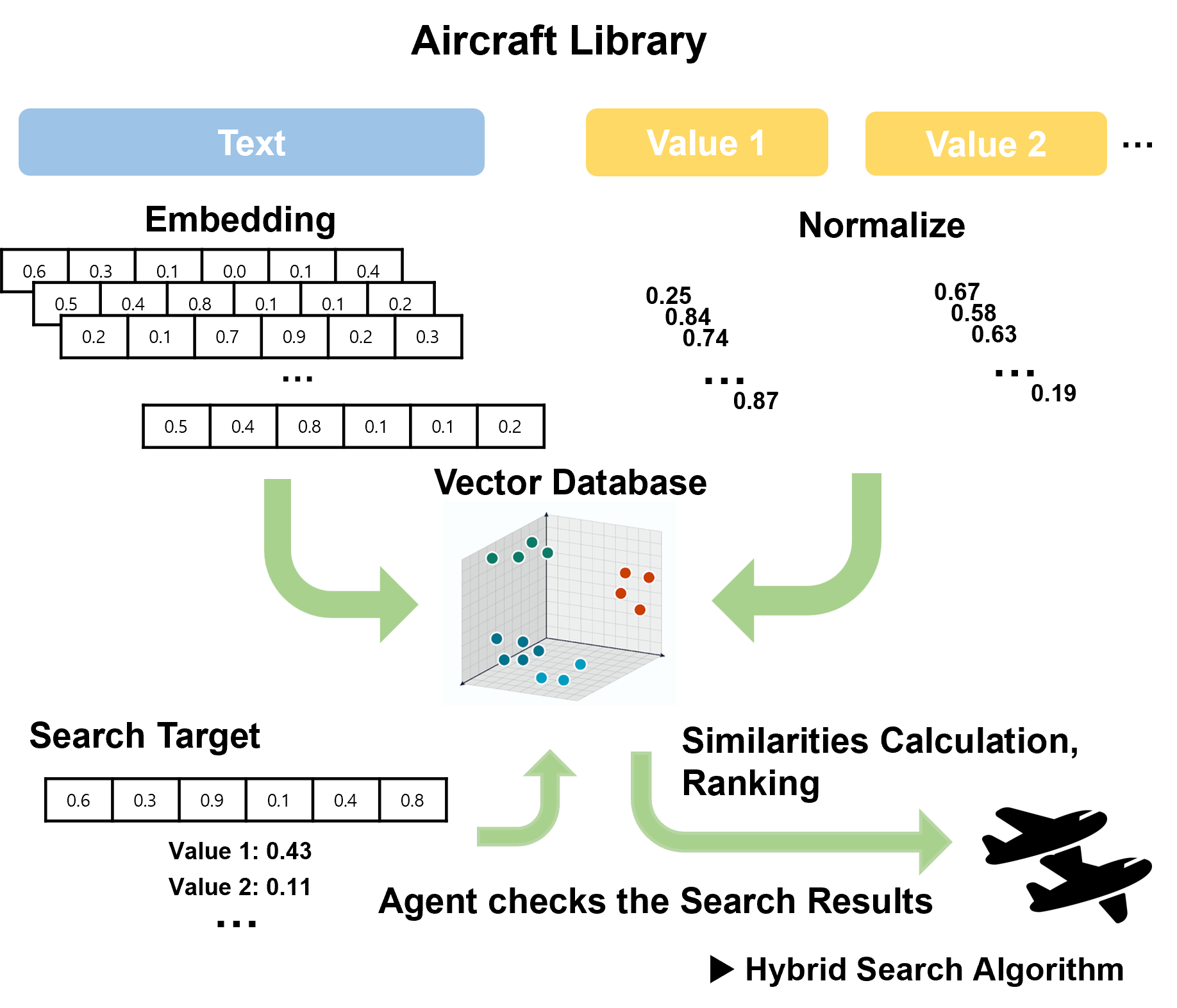}
\caption{Hybrid search algorithm employed in the aircraft library. Textual attributes are embedded, and numerical parameters are normalized for integrated retrieval. Candidate aircraft are ranked based on their similarity to the target specifications, followed by suitability assessment by the Library Agent.}\label{AL}
\end{figure}

\
The proposed HoQ multi-agent framework consists of the following agents:

\begin{enumerate}

\item \textbf{Prompt Interpreter Agent}

The Prompt Interpreter Agent converts customer statements into a typed requirement schema, populating the customer requirement block of the HoQ. Through the interactive questioning process shown in Figure~\ref{fig2}, the agent identifies undefined requirements, generates questions with reference values from known aircraft, and evaluates user responses until sufficient information is obtained.

\item \textbf{Aircraft Library Agent}

The Aircraft Library Agent identifies comparable aircraft based on the target aircraft requirements using the hybrid search algorithm illustrated in Figure~\ref{AL}. As part of the workflow shown in Figure~\ref{fig2}, the LLM evaluates the suitability of the six retrieved candidates and selects the final competitors. Their requirements and design variable values populate the corresponding HoQ blocks.

\item \textbf{Relation Scoring Agent}

The Relation Scoring Agent evaluates the relationships between customer requirements and design variables, as well as correlations among design variables. The free text Concept field is first summarized to provide contextual information for each relationship assessment. The agent constructs task-specific queries and employs GraphRAG to retrieve relevant engineering knowledge for each relationship assessment, as illustrated in Figure~\ref{fig2}. Requirement-to-design variable relationships are assessed using the signed QFD ordinal scale ($\pm9,\pm3,\pm1,0$), while correlations among design variables are evaluated on the HoQ roof scale ($-2$ to $+2$). Column-wise weighted aggregation determines the technical importance and subsequent generation order of each design variable. The GraphRAG paths and decision rationales are recorded for each assessment.

\item \textbf{Design Agent}

The Design Agent determines design variable values sequentially according to their technical importance. Each decision incorporates customer requirements, competitor values, the corresponding relationship column, and previously determined variables. Through the agentic GraphRAG workflow illustrated in Figure~\ref{fig2}, the agent performs iterative reasoning using relevant engineering knowledge, with the competitor range serving as a reference. The design rationale and associated agentic GraphRAG path are recorded for each decision.

\end{enumerate}

All data transfers between agents follow JSON formats defined by explicit schemas, consistent with prior multi-agent systems that use structured outputs to support reliable downstream coordination. In our implementation, schema validity is further enforced during generation through constrained decoding at the token level, rather than through parsing and retry after generation \cite{yang2026sql}.  

\subsection{Aircraft Library}
\label{sec:Library}
The aircraft library provides representative examples that link customer requirements with corresponding design variables, thereby connecting knowledge from existing aircraft designs to the development of new design concepts. To ensure consistent aircraft identification across different data sources, standardized aircraft type designators were obtained from the International Civil Aviation Organization (ICAO) Doc 8643 Aircraft Type Designators database \cite{icao2025doc}. As ICAO Doc 8643 provides limited information on aircraft design specifications, these designators were subsequently used as search keywords to automate the collection of aircraft descriptions and specifications from publicly accessible sources, primarily Wikipedia.

Although Wikipedia was used as the primary collection interface, many of its aircraft specifications are referenced from manufacturer documents and established aviation sources, such as \textit{Jane’s All the World’s Aircraft}. To enable their use within the proposed framework, the information collected from these sources must first be converted into a structured format. The collected data were then processed by an LLM, which extracted and organized the relevant information according to a predefined aircraft library schema. This automated workflow reduces the manual effort required to collect and structure heterogeneous aircraft data while maintaining a consistent format across different aircraft types.

Aircraft with similar numerical requirements may differ in their missions and design concepts, while aircraft with similar textual descriptions may differ in their numerical requirements. To account for both aspects, the resulting library supports hybrid retrieval that combines search over numerical parameters with semantic text search. Numerical retrieval identifies aircraft with similar requirement values, whereas textual retrieval captures similarities in mission descriptions and design concepts. To focus semantic retrieval on the key characteristics relevant to aircraft selection, the Aircraft Library Agent summarizes the input requirements into a concise search representation, which is subsequently tokenized and embedded into a vector space. By combining normalized numerical and semantic similarities, the retrieval mechanism constructs a ranked candidate set. The Aircraft Library Agent then evaluates these candidates against the customer requirements and design context, selecting suitable competitor or reference aircraft for incorporation into the HoQ table.

\subsection{Design Knowledge Graph}
\label{sec:kg}
\begin{figure*}[!t]
\centering
\includegraphics[width=0.98\linewidth]{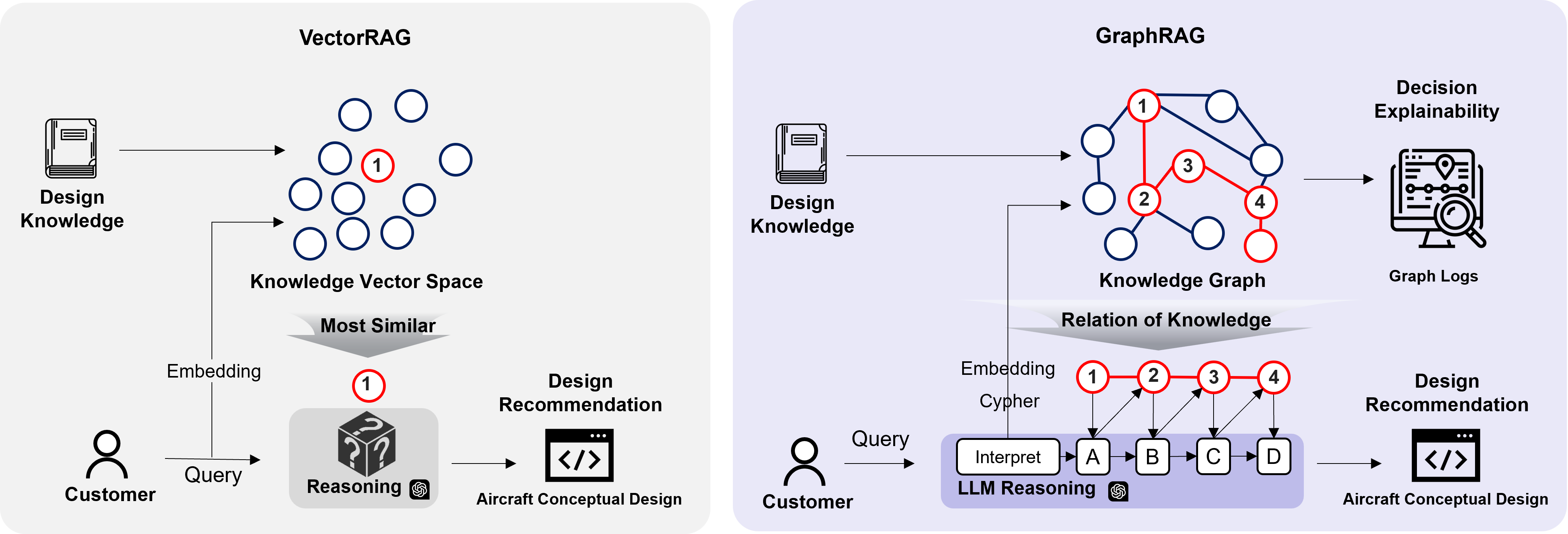}
\caption{Comparison of VectorRAG and GraphRAG for aircraft conceptual design. VectorRAG retrieves knowledge based on embedding similarity, while the subsequent LLM reasoning process remains largely opaque. In contrast, GraphRAG utilizes explicit knowledge relationships to support structured reasoning and provides traceable graph traversal paths for improved decision explainability.}\label{fig:VvG}
\end{figure*}

The design knowledge graph was constructed to provide the LLM agents with reliable aircraft design knowledge without requiring the model itself to be retrained whenever new or specialized design information is needed. The graph serves as an external knowledge source for RAG, allowing the agents to retrieve relevant design relationships, empirical correlations, and supporting information during the design process. As illustrated in Figure~\ref{fig:VvG}, GraphRAG was adopted rather than conventional VectorRAG to preserve explicit relationships among design concepts during retrieval, which is particularly important for representing the interdependencies among aircraft design variables, empirical correlations, and constraints.\cite{edge2025graphrag}

\subsubsection{Design Knowledge Preprocessing}
The construction of the design knowledge graph requires engineering knowledge to be extracted from source materials while preserving the relationships and context necessary for retrieval. Aircraft conceptual design textbooks systematically present design principles, empirical correlations, and relationships among design variables, making them suitable sources of such knowledge. In this study, source materials were collected from an aircraft conceptual design textbook \cite{sadraey}. Although these documents are generally well organized for human interpretation, their original PDF structures, including multi-column layouts, tables, equations, figures, and hierarchical section structures, are not directly suitable for machine based retrieval. Direct extraction from such documents can disrupt the intended reading order, mix unrelated textual elements, and separate figures or equations from their corresponding explanatory context, thereby introducing errors into downstream retrieval and generation processes.

\begin{figure}[!b]
\centering
\includegraphics[width=0.98\linewidth]{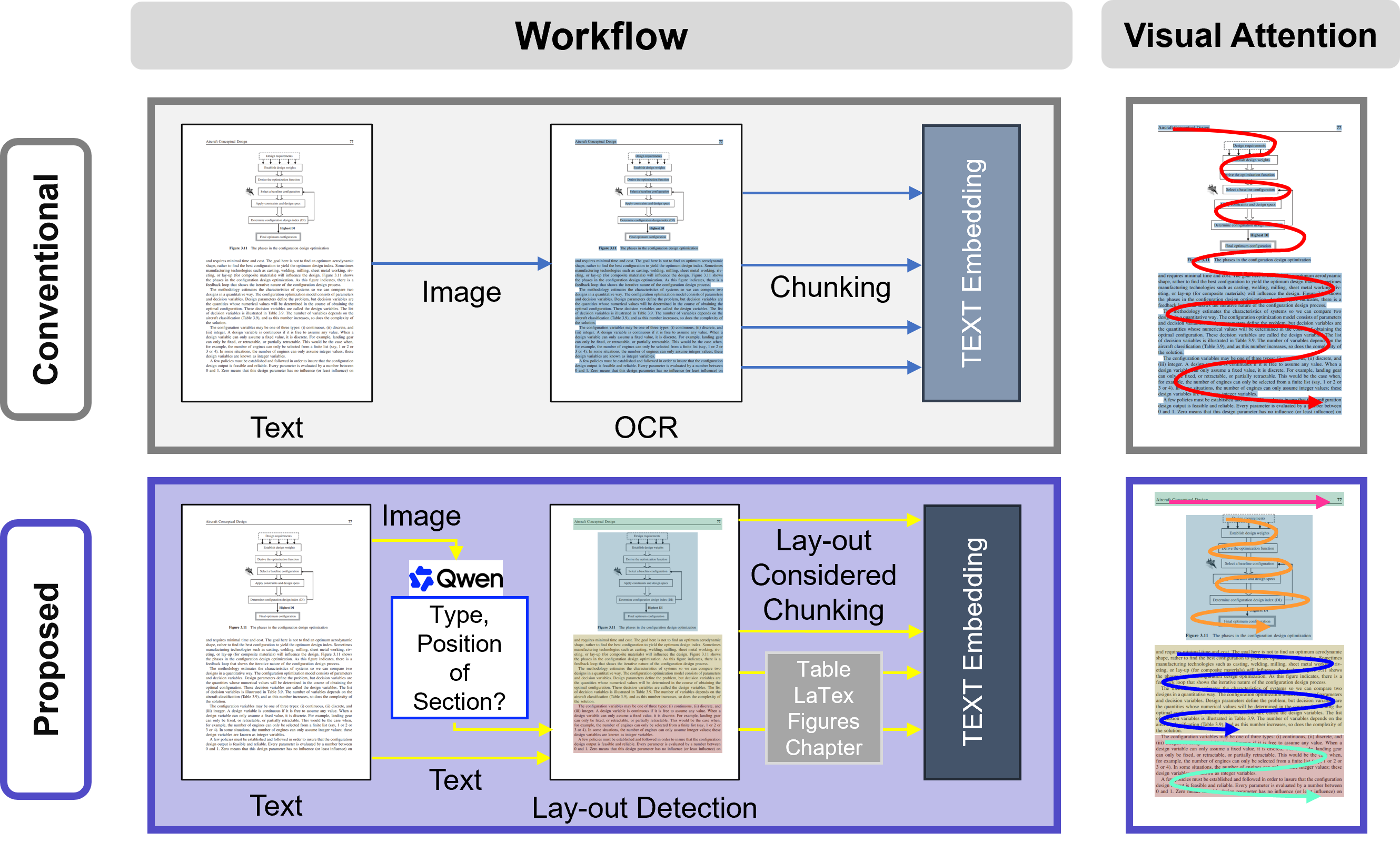}
\caption{Comparison of conventional preprocessing and the proposed Human-Like Reading (HLR) approach. Conventional processing extracts and embeds textual content, whereas HLR incorporates visual attention to identify and interpret document elements, including chapters, paragraphs, figures, and tables, while preserving their structural hierarchy and contextual relationships.}\label{OCR}
\end{figure}

To address these limitations, the proposed Human-Like Reading (HLR) approach incorporates visual document information into preprocessing, in contrast to conventional text extraction and embedding, as illustrated in Figure~\ref{OCR}. The collected documents were processed using olmOCR 2 \cite{olmocr2}, a vision language model (VLM) based document parsing system. The system employs visual document classification and layout aware parsing to distinguish different content types and minimize unintended mixing between adjacent or structurally unrelated elements. It also identifies figure locations within the source documents, allowing individual figures to be cropped, stored separately, and linked to their corresponding textual context for subsequent processing.

\begin{figure}[!b]
\centering
\includegraphics[width=0.98\linewidth]{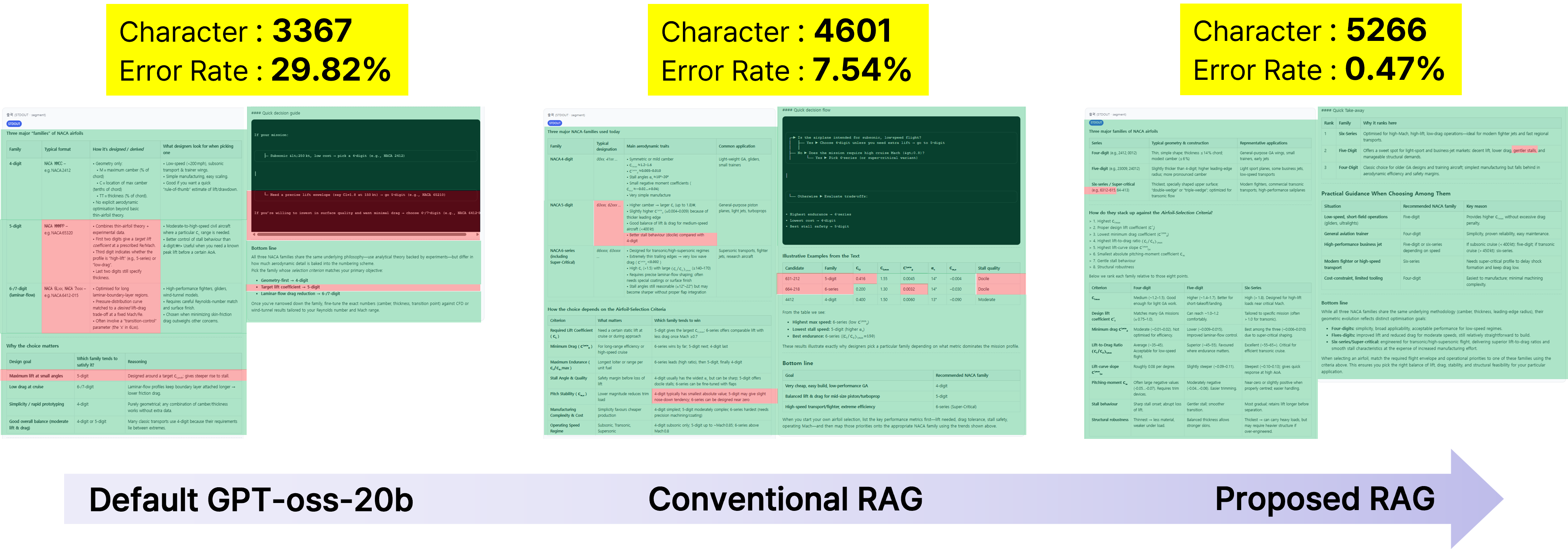}
\caption{Comparison of generated responses to an aircraft design question across No RAG, Conventional RAG, and Proposed RAG. The proposed approach achieves the lowest error rate while generating the longest response, demonstrating improved accuracy and greater response length in aircraft design related question answering.}\label{fig3}
\end{figure}

Through this procedure, textual content and mathematical expressions were converted into structured Markdown and LaTeX formats, while figures were separately extracted and summarized in text form. The resulting outputs preserved the logical organization of the original documents while providing a structured, machine readable representation suitable for retrieval and downstream LLM processing. As illustrated in Figure~\ref{fig3},  this conversion process improves the accessibility and reliability of source materials for LLM agents, thereby enhancing response fluency and reducing errors in answers to design knowledge specific questions. The processed outputs were subsequently incorporated into the design knowledge data.

\subsubsection{Design Knowledge Graph Construction}
The design knowledge graph provides the LLM agents with a structured representation of aircraft design knowledge and serves as a traceable foundation for explainable reasoning. To explicitly represent semantic and structural connections among distinct knowledge units, knowledge is represented as triples consisting of entities and their relationships. The document hierarchy established during parsing is retained in the knowledge graph to preserve relationships between chapters and their associated knowledge segments.

Each knowledge segment is represented as an entity and embedded in a high dimensional vector space. For mathematical expressions, an LLM generates contextual descriptions using the two preceding and two following paragraphs to preserve their engineering meaning. These descriptions are incorporated into the entity representations and used to identify semantically related knowledge. Candidate relationships are identified through embedding similarity and evaluated by an LLM to establish SimilarTo or SequentialTo relationships. SimilarTo edges represent semantic proximity between entities, with cosine similarity scores retained as edge weights. SequentialTo edges preserve contextual continuity between knowledge segments whose information should be considered together. Restricting relation assessment to semantically relevant candidates limits excessive edge formation and maintains a tractable graph structure.

\subsubsection{Retrieval Augmentation Generation(RAG)}
GraphRAG employs two complementary retrieval pathways corresponding to the document hierarchy and semantic similarity relationships established during graph construction. Previous research on Think-on-Graph has examined the influence of graph exploration depth on reasoning performance, highlighting the importance of controlling traversal depth \citep{sun2024tog}. Similarly, Reasoning on Graphs has demonstrated the benefits and tradeoffs of retrieving multiple reasoning paths, providing a basis for considering multiple candidates during knowledge retrieval \citep{luo2024rog}.

To incorporate both retrieval pathways while limiting the scope of graph exploration, the retrieval procedure selects two initial entities, one through the chapter hierarchy and the other through semantic similarity relationships. Starting from these entities, the graph is traversed to a maximum depth of two hops according to a predefined traversal policy. Outgoing SimilarTo edges are prioritized in descending order of their stored cosine similarity scores, while SequentialTo edges provide contextual extensions to the retrieved entities. This fixed traversal policy ensures consistent graph exploration for identical initial entities and graph states. The resulting knowledge is then provided to the corresponding LLM agent as supporting evidence for its specific reasoning task, as described below.

\noindent\textbf{Relation Scoring Agent}

\begin{figure}[!t]
\centering

\begin{minipage}{0.98\linewidth}
    \raggedright
    {\footnotesize\textbf{(a) Relation Scoring Agent}}\par\vspace{3pt}
    \includegraphics[width=\linewidth]{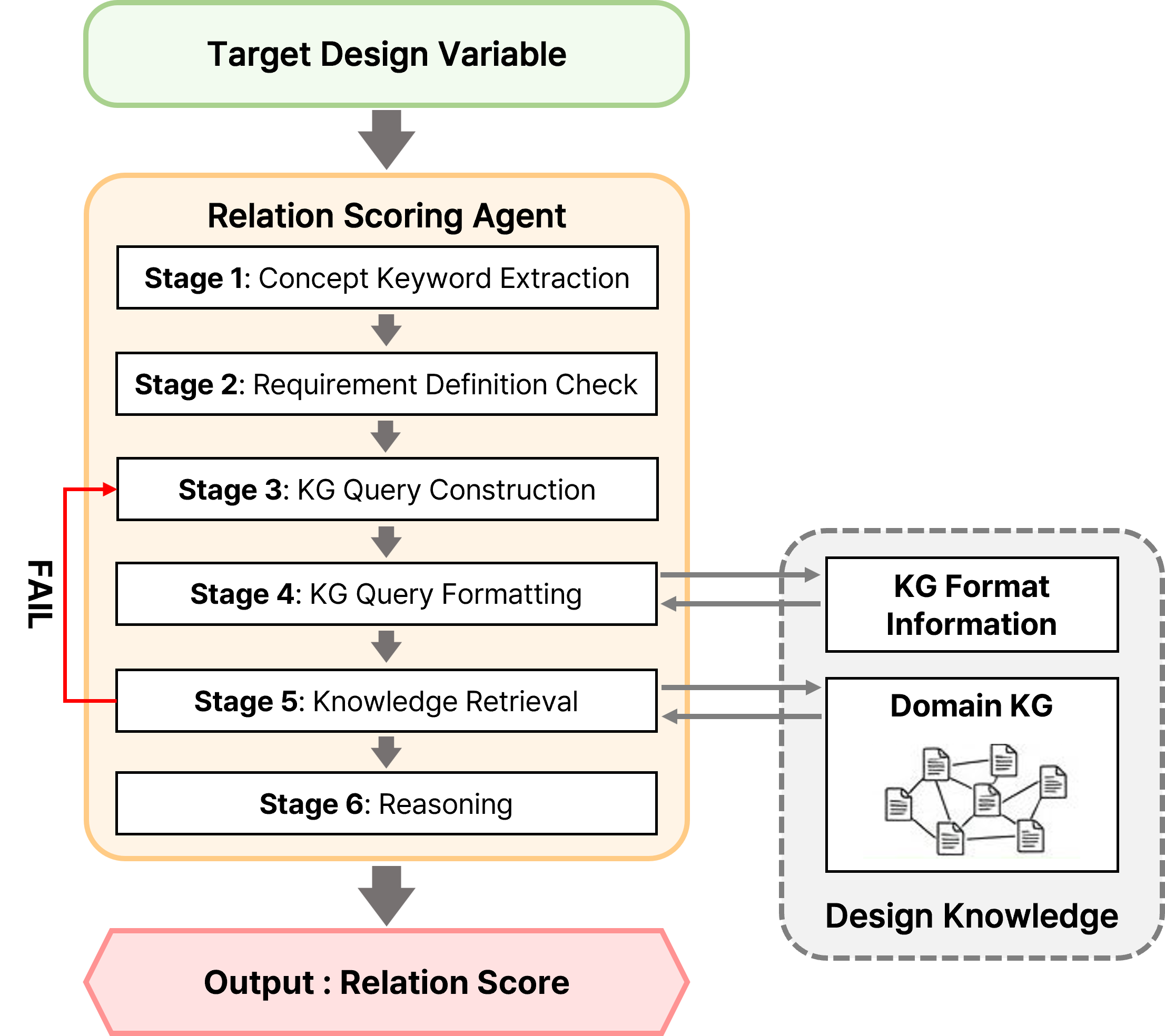}
\end{minipage}

\par\vspace{10pt}

\begin{minipage}{0.98\linewidth}
    \raggedright
    {\footnotesize\textbf{(b) Design Agent}}\par\vspace{3pt}
    \includegraphics[width=\linewidth]{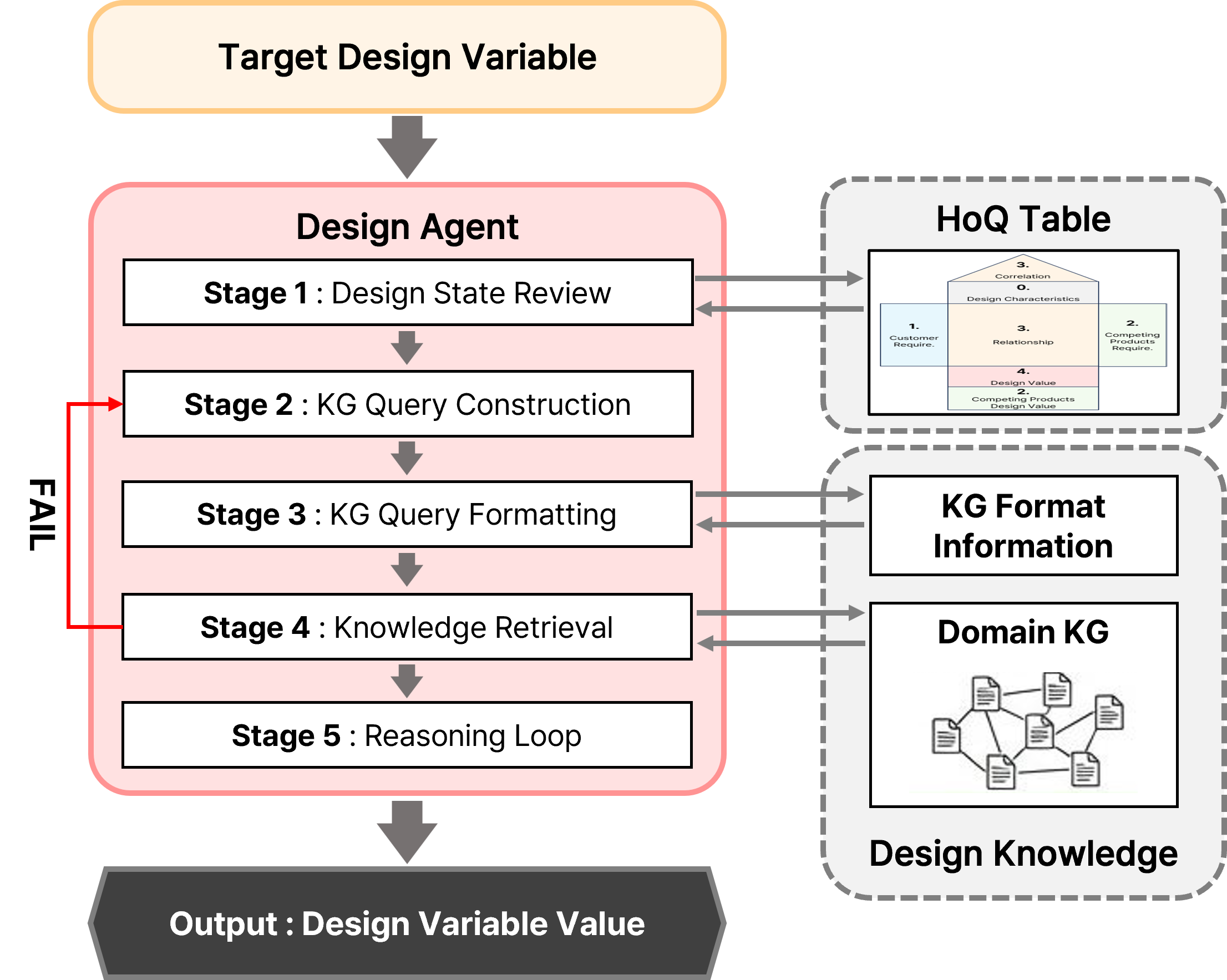}
\end{minipage}
\caption{Workflows of the proposed agents incorporating GraphRAG. (a) The Relation Scoring Agent extracts keywords from textual concept requirements and evaluates requirement-to-design relationships through knowledge retrieval and relevance assessment. (b) The Design Agent reviews previously established design information and estimates target design variable values through a dedicated iterative reasoning loop using HoQ information and retrieved domain knowledge. Both agents employ KG query construction, formatting, and knowledge retrieval procedures..}\label{fig4}
\end{figure}

The Relation Scoring Agent evaluates each relationship in the HoQ matrix independently, as illustrated in Figure~\ref{fig4}(a). For each combination of a customer requirement and a design variable, a query is constructed using the corresponding requirement, the design variable under evaluation, and the user-provided concept description, which summarizes the intended mission and aircraft configuration. The retrieved evidence is therefore specific to the individual matrix cell rather than shared across the matrix, allowing the same requirement--variable pair to retrieve different evidence under different aircraft concepts. The resulting evidence is then used directly to assign the relationship strength in a single pass, with one GraphRAG operation performed per cell.

\medskip
\noindent\textbf{Design Agent}

During the determination of each aircraft design variable, the Design Agent follows a five-stage workflow that integrates HoQ information with knowledge retrieved from the GraphRAG. The workflow begins by receiving all available design context, from which a knowledge request and subsequently structured KG queries are formulated, followed by retrieval and evaluation. The agent then considers the retrieved knowledge together with the original design context in the final reasoning loop. This overall procedure is summarized in Figure~\ref{fig4}(b).

The Design Agent initially retrieves baseline engineering knowledge relevant to the current design variable, including typical value ranges and empirical relationships. However, determining a design variable requires the consideration of multiple engineering relationships and constraints, which may not be adequately addressed by a single query. To this end, the Design Agent employs an agentic RAG process in which additional queries are iteratively formulated based on the design context and previously retrieved knowledge. For example, when determining the wing area of a business jet, the agent may examine empirical relationships with MTOW and payload, typical wing loading ranges, and geometric constraints involving wingspan and aspect ratio. Through this iterative process, the agent synthesizes complementary engineering knowledge from multiple perspectives to determine the design variable.

\subsection{Aircraft CAD and Report Interface}
\label{sec:Interface}

\begin{figure*}[!t]
\centering
\includegraphics[width=0.98\linewidth]{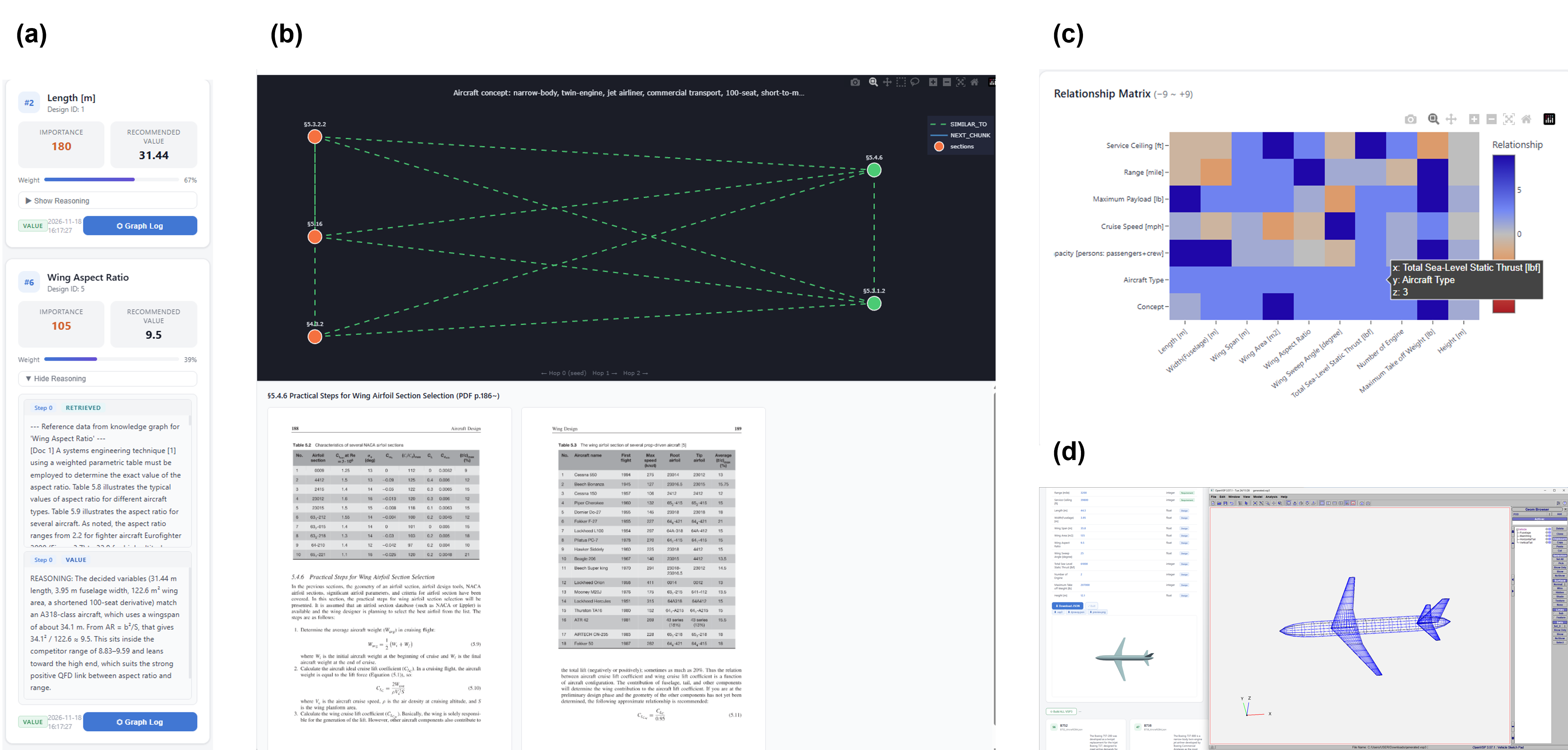}
\caption{Demonstration interface illustrating how the proposed framework supports the review, verification, and downstream use of design decisions: (a) design recommendations accompanied by textual explanations of how each design variable was determined, allowing engineers to examine the underlying design rationale; (b) knowledge graph traversal paths and reference sources, enabling engineers to trace and inspect the engineering knowledge used to support each recommendation; (c) visualization of the HoQ relationship matrix as a heatmap, allowing engineers to inspect and verify the assessed relationships between requirements and design variables; and (d) direct transfer of the determined design variables to external engineering tools, demonstrated using OpenVSP, to facilitate subsequent design and multidisciplinary design optimization (MDO) processes.}\label{fig:interface}
\end{figure*}

Once the proposed LLM framework determines the aircraft variables, an HTML based report is automatically generated to provide the user with a comprehensive record of the decision making process. The report includes the visualized GraphRAG traversal associated with each generated parameter, the LLM’s reasoning dialogue, the selected competitor aircraft, the resulting design variables, and the corresponding HoQ relationship scores. This enables engineers to review the evidence and reasoning underlying each design decision. An example of the generated report interface is shown in Figure~\ref{fig:interface}.

The framework also incorporates an automated conversion module that translates the determined design variables into an editable aircraft geometry. In the present implementation, OpenVSP is employed to generate a parametric aircraft model\cite{mcdonald2022}. The generated geometry provides engineers with an initial configuration that can be further refined using appropriate geometric modeling and engineering analysis tools. This configuration can subsequently serve as a starting point for physics-based analysis and multidisciplinary design refinement.

\section{Benchmark Design and Evaluation Metrics}\label{Benchmark}
\subsection{Benchmark Target}\label{bt}
The benchmark was designed to evaluate whether the proposed framework can infer plausible design variables from the requirements of existing aircraft. Although newly developed blueprint designs would provide ideal reference cases, generating such designs would require substantial expert effort, multidisciplinary optimization, and computational resources, while validated industrial design data are rarely publicly available. Existing aircraft therefore provide a practical alternative because their finalized configurations reflect established engineering practice, certification constraints, and operational requirements.

Beyond these engineering and operational considerations, aircraft design involves complex trade-offs among aerodynamic, structural, propulsive, economic, manufacturing, and societal factors. Each aircraft may therefore be regarded as a practical approximation of a historically situated optimum shaped by the technological capabilities, socioeconomic conditions, and design constraints of its development era. Accordingly, the benchmark assesses the extent to which the proposed framework can recover design characteristics consistent with such historically realized design outcomes from the corresponding requirements.

Benchmark targets were selected from the Aircraft Library of 302 aircraft described in Section~\ref{sec:Library}. Representative aircraft were chosen within each class to capture characteristic design relationships, while highly legacy aircraft developed under substantially different design philosophies were excluded to reduce temporal confounding.

To assess the robustness of the proposed framework beyond its existing knowledge coverage, the benchmark was divided into ID and OOD cases according to the aircraft types covered by the engineering knowledge represented in the KG. The ID benchmark comprises four groups: business jets, single-aisle commercial transports, twin-aisle commercial transports, and conventional military and transport aircraft. Five targets were selected from each group, yielding 20 ID cases. Five subsonic military UAVs were additionally selected as OOD cases because they are sparsely represented in the library and exhibit design characteristics that differ substantially from the predominantly manned aircraft dataset. The complete benchmark therefore contains 25 aircraft, as listed in Table~\ref{tab:benchmark_aircraft}.

Delta wing, transonic, and supersonic aircraft were excluded because the design references used to construct the knowledge base indicate that these configurations require distinct aerodynamic assumptions, sizing relationships, and design procedures. Including them without the corresponding specialized design knowledge would make it difficult to distinguish limitations due to insufficient knowledge coverage from those of the proposed framework itself.

\begin{table}[t]
\centering
\footnotesize
\setlength{\tabcolsep}{4pt}
\caption{Aircraft targets used in the benchmark evaluation.}
\label{tab:benchmark_aircraft}
\begin{tabular}{lll}
\toprule
\textbf{Class} & \textbf{ICAO Code} & \textbf{Aircraft} \\
\midrule

\multicolumn{3}{l}{\textit{Business Jet}} \\
& LJ60 & Bombardier Learjet 60 \\
& E550 & Embraer EMB-550 Legacy 500 \\
& C56X & Cessna 560XL Citation Excel \\
& G280 & Gulfstream G280 \\
& E55P & Embraer EMB-505 Phenom 300 \\
\midrule

\multicolumn{3}{l}{\textit{Commercial (Narrow-body)}} \\
& B736 & Boeing 737-600 \\
& CRJ7 & Bombardier CRJ-700 \\
& A321 & Airbus A321 \\
& C919 & COMAC C919 \\
& B717 & Boeing 717-200 \\
\midrule

\multicolumn{3}{l}{\textit{Commercial (Wide-body)}} \\
& B788 & Boeing 787-8 Dreamliner \\
& B773 & Boeing 777-300 \\
& DC10 & McDonnell Douglas DC-10 \\
& A332 & Airbus A330-200 \\
& B743 & Boeing 747-300 \\
\midrule

\multicolumn{3}{l}{\textit{Military Transport / General}} \\
& KC2 & Kawasaki C-2 \\
& C17 & Boeing C-17 Globemaster III \\
& C5M & Lockheed Martin C-5M Super Galaxy \\
& E390 & Embraer KC-390 \\
& C15 & McDonnell Douglas YC-15 \\
\midrule

\multicolumn{3}{l}{\textit{Military UAV}} \\
& GJ11 & Hongdu GJ-11 Sharp Sword \\
& Q4 & Northrop Grumman RQ-4 Global Hawk \\
& XQ58 & Kratos XQ-58A Valkyrie \\
& MQ28 & Boeing MQ-28 Ghost Bat \\
& Q25 & Boeing MQ-25 Stingray \\
\bottomrule
\end{tabular}
\end{table}

\subsection{Anonymized Leave-One-Out-Cross-Validation(a-LOOCV)} \label{ALOOCV}
Leave-one-out-cross-validation (LOOCV) is widely used in machine learning to evaluate generalization performance while maximizing the use of available data. In conventional LOOCV, one sample is excluded from the training set, the model is retrained using the remaining samples, and its performance is evaluated on the excluded sample. In the present benchmark, the input for each held-out aircraft is constructed from the requirement fields associated with that aircraft, while the corresponding aircraft design variables are treated as prediction targets.

Direct use of the original requirement descriptions, however, may allow the model under evaluation to identify the target aircraft and recall its actual design specifications. In some cases, the design concept field contains the aircraft name, manufacturer, model designation, entry period, or other identifying attributes. Because the evaluated LLM has already been pre-trained on large and incompletely documented corpora, such cues may allow it to recognize the target aircraft and recall published specifications rather than infer the design variables from the stated requirements.

A strict analogue of conventional LOOCV would require retraining the LLM after excluding all information associated with each benchmark aircraft from its pre-training corpus. This is impractical because capable LLMs are expensive to retrain, their pre-training corpora are generally not disclosed at the granularity needed to remove individual aircraft records, and complete exclusion of semantically related information would remain difficult to verify. Smaller models with more transparent training data are also poorly suited to this task due to their limited ability to comprehend and reason over the input text.

To mitigate this problem, the benchmark inputs are anonymized before evaluation. Directly identifying attributes are removed, and the concept descriptions are rewritten using only mission purpose, operating environment, configuration requirements, and relevant functional characteristics. This preserves the engineering information needed for conceptual design inference while reducing the likelihood that the model can identify the benchmark aircraft through memorized textual cues.

This design is supported by prior work on entity specific parametric shortcuts in LLMs. Wang et al. \cite{wang2023} showed that replacing explicit entity mentions with abstract placeholders can reduce entity bias and suppress conflicts between parametric and contextual knowledge. Subsequent work showed that entity anonymization can reduce an LLM's reliance on memorized internal knowledge and encourage greater use of externally provided information \cite{sheikhi2025}. More recently, anonymization has been employed in model evaluation to test whether models can infer the identity of a hidden entity and exploit memorized knowledge instead of solving the intended prediction task \cite{chen2025}. Based on these findings, the present study adopts anonymization as a practical leakage control within a-LOOCV. In addition to prompt anonymization, the target aircraft and its derivative family are excluded from the reference library to further reduce potential information leakage.

\subsection{Metrics}
\label{sec:metrics}

\subsubsection{Accuracy} \label{sec:accuracy_met}

Accuracy is assessed from two complementary perspectives against the known design variables of each held-out aircraft under the a-LOOCV. For the proposed framework, each target aircraft is evaluated over 30 repeated runs, and the mean prediction is used as the representative estimate for each design variable. For aircraft $i$ and design variable $j$, the mean prediction is defined as

\begin{equation}
\hat{y}_{i,j}
=
\frac{1}{N_r}
\sum_{r=1}^{N_r}
\hat{y}_{i,j}^{(r)},
\qquad N_r = 30,
\end{equation}

where $\hat{y}_{i,j}^{(r)}$ denotes the prediction from repetition $r$.

First, the prediction accuracy of the proposed framework at tolerance level $\tau$ is defined as

\begin{equation}
A_{\tau}
=
\frac{1}{N}
\sum_{i,j}
\mathbf{1}
\left(
\frac{
\left|
\hat{y}_{i,j} - y_{i,j}
\right|
}{
\left|
y_{i,j}
\right|
}
\leq \tau
\right)
\times 100\%,
\end{equation}

where $y_{i,j}$ denotes the actual value of design variable $j$ for aircraft $i$, $N$ is the number of evaluated design variable predictions in the group considered, and $\mathbf{1}(\cdot)$ denotes the indicator function. The rates are reported for $\tau = 0.15$, $0.20$, and $0.25$, both by aircraft class and across the overall benchmark.

Second, the proposed framework and the competing methods are compared using the prediction error from the corresponding held-out aircraft value in each a-LOOCV case, defined as

\begin{equation}
e_{i,j}
=
\frac{
\left|
\hat{y}_{i,j} - y_{i,j}
\right|
}{
\left|
y_{i,j}
\right|
}
\times 100\%.
\end{equation}

For each aircraft, the prediction errors are averaged across the evaluated design variables to obtain the mean prediction error. The resulting mean prediction errors are aggregated by aircraft class and across the overall benchmark to compare the proposed framework with the competing methods.

\subsubsection{Consistency}

Given the stochastic nature of LLM responses, consistency is evaluated to assess the reproducibility of design decisions under identical input conditions. The response consistencies of the Relation Scoring Agent and Design Agent were evaluated separately over repeated runs because the two agents perform fundamentally different inference tasks and employ different GraphRAG structures. The Relation Scoring Agent evaluates the relationship between a predefined requirement and a predefined design variable pair in the context of the target aircraft concept and uses a conventional GraphRAG pipeline to support this bounded judgment. Its consistency metrics were therefore selected to emphasize pairwise exactness and reproducibility across repeated executions. In contrast, the Design Agent integrates multiple retrieved sources and previously determined design information to generate a new design variable through an agentic GraphRAG process. Because semantically equivalent retrieval and reasoning paths need not be identical at the token, keyword, or node level, consistency was evaluated using cosine similarity in the embedding space. This distinction allows the evaluation criterion for each agent to reflect both the nature of its output and the structure of its retrieval and reasoning process.

\paragraph{Relation Scoring Agent Consistency}

Different query formulations for the same requirement and design variable pair may lead to variations in retrieved knowledge and final relation scores. To examine whether GraphRAG mitigates the effects of query variability, exact-match rates were compared between query generation and knowledge retrieval. The query exact-match rate was defined as the proportion of trials in which the generated query exactly matched the most frequent query. Each retrieved graph path was represented as a set of nodes, and the retrieval exact-match rate was defined as the proportion of trials in which the retrieved node set exactly matched the most frequent node set. The consistency multiplier was defined as the ratio of the retrieval exact-match rate to the query exact-match rate, with values greater than one indicating higher exact-match consistency after retrieval.

To account for partial overlap between retrieved paths, the Jaccard coefficient was also employed:
\begin{equation}
J(A,B) = \frac{
\left|A \cap B\right|
}{
\left|A \cup B\right|
}.
\label{eq:jaccard}
\end{equation}
Here, $A$ denotes the modal node set, whereas $B$ denotes the node set retrieved in an individual trial. Jaccard similarities were averaged for each HoQ cell, with higher values indicating greater retrieval consistency. Finally, normalized variance (nvar) was used to assess the stability of final relation scores across 30 repeated trials. Lower values indicate greater stability.

\paragraph{Design Agent Consistency}

Unlike the GraphRAG employed by the Relation Scoring Agent, the agentic GraphRAG employed by the Design Agent allows both query generation and graph traversal to adapt to the evolving reasoning process. Consequently, query content and retrieval paths may vary substantially across repeated executions. Different reasoning paths may retrieve distinct sets of graph nodes that convey semantically similar engineering knowledge. Therefore, node overlap alone may not adequately capture retrieval consistency. To assess semantic consistency at both the retrieval and reasoning loop stages, the retrieved knowledge and generated reasoning responses were separately embedded into 768-dimensional vectors. For two embedding vectors, $\mathbf{a}$ and $\mathbf{b}$, cosine similarity is defined as
\begin{equation}
S_{\mathrm{cos}} 
\left( \mathbf{a},\mathbf{b} \right)
=
\frac{
\mathbf{a}^{\mathsf{T}}\mathbf{b}
}{
\left\lVert\mathbf{a}\right\rVert_2
\left\lVert\mathbf{b}\right\rVert_2
}.
\label{eq:cosine_similarity}
\end{equation}
For each design variable, cosine similarities were calculated across all pairs of trials and averaged separately for retrieved knowledge and generated reasoning responses. Higher values indicate greater semantic consistency at the corresponding stage.

\subsubsection{Comparative Performance and Statistical Analysis}
\label{sec:comparative}

In both the ablation study and the evaluation of the framework with commercial LLMs, each experimental configuration was compared with a reference configuration to assess its effect on prediction performance. Performance change was defined as the relative change in mean absolute percentage error (MAPE) with respect to the reference configuration, expressed as

\begin{equation}
\Delta E_{a,i}
=
\frac{E_{a,i}-E_{\mathrm{ref},i}}
{E_{\mathrm{ref},i}}
\times 100\%.
\end{equation}

Here, $E_{a,i}$ denotes the mean prediction error for aircraft $i$ under experimental configuration $a$, and $E_{\mathrm{ref},i}$ denotes the corresponding mean prediction error under the reference configuration. Performance change is expressed as a percentage (\%), with positive values indicating increased prediction error and negative values indicating reduced prediction error relative to the reference configuration.

\section{Performance Evaluation of the Proposed Framework} \label{sec:baseline}
Empirical sizing relationships and data driven estimation are widely used in aircraft conceptual design to determine design variables from given requirements. Accordingly, the performance of the proposed framework was evaluated against three conventional methodologies: the basic Raymer method, a refitted Raymer method, and a purely data driven method \cite{raymer2018}. The basic Raymer method provides a reference based on established empirical aircraft sizing relationships, while the refitted Raymer method isolates the effect of recalibrating those relationships using the present aircraft database. For the purely data driven baseline, a k-nearest-neighbor (k-NN) surrogate model was adopted to estimate design variables directly from neighboring aircraft without imposing predefined analytical relationships. Together, these baselines provide complementary reference points for evaluating the proposed framework.

\subsection{Experimental Setup}
\subsubsection{Basic and Refitted Raymer Method}

Two Raymer based methods are considered, as summarized in Table~\ref{tab:raymer_models}: a basic Raymer method and a refitted Raymer method \cite{basgall2020}, \cite{ali2026}. The baseline directly applies the corresponding published empirical sizing relationships without calibration to the evaluation dataset. Where applicable, the refitted method re-estimates the original Raymer coefficients using the training aircraft remaining after the target exclusions defined by the a-LOOCV procedure. For aspect ratio, sweep angle, and fuselage width, the original formulations are replaced by continuous empirical relationships fitted to the same training aircraft.

For MTOW, thrust, fuselage length, wing area, and aircraft height, the refitted method preserves the original functional forms while recalibrating their coefficients. Both MTOW formulations employ the same mission fuel fraction calculation and Breguet-based mission model, differing only in the power-law coefficients of the empty weight fraction equation. For thrust and fuselage length, Raymer's published category-dependent coefficients are replaced with estimates obtained through log--log least-squares regression. The effective lift coefficient used in the wing loading relation, fixed at 0.5 in the basic method, is estimated from the training aircraft, as is the proportionality coefficient relating aircraft height to fuselage length.

For aspect ratio and sweep angle, the basic method relies on an aircraft category and a piecewise rule, respectively. Recalibrating coefficients alone would preserve these dependencies. The refitted method instead models aspect ratio as a continuous function of design range and replaces the piecewise sweep rule with a linear regression on cruise Mach number.

Fuselage width is likewise treated differently between the two methods. The basic method first maps passenger capacity to a representative cabin layout, using six seats per row and one aisle for capacities up to 200 passengers, eight seats and two aisles for 200--300 passengers, nine seats and two aisles for 300--400 passengers, and ten seats and two aisles above 400 passengers. The resulting seating and aisle arrangement is then converted to fuselage width using the geometric cabin relation given in Table~\ref{tab:raymer_models}. In the refitted method, this discrete layout procedure is replaced by a continuous regression between passenger capacity and fuselage width.

Wing span does not require an independent basic or refitted method because it is obtained deterministically from the corresponding aspect ratio and wing area estimates. Engine count is also treated separately because Raymer does not provide a direct engine count sizing equation. The baseline therefore combines the total takeoff thrust requirement with a minimum engine count constraint and a maximum allowable thrust per engine of $150{,}000$ lbf, selected as a benchmark upper bound based on the maximum thrust capability of current engine testbeds from major manufacturers \cite{easa2023ge90},\cite{nrc2019}. The minimum engine count floor is set according to the design category, with values of two, one, and two for applicable civil transport, uninhabited, and military aircraft, respectively; the military value is introduced only as a benchmark specific assumption \cite{faa2026part23},\cite{faa2026part25}. Because this procedure is not a Raymer relationship that can be directly recalibrated, no corresponding refitted method is defined. Instead, a requirement space k-NN estimate is reported only as a supplementary data driven reference.

\begin{table*}[!t]
\centering
\caption{Summary of the baseline and refitted Raymer-based sizing models.}
\label{tab:raymer_models}

\footnotesize
\setlength{\tabcolsep}{4pt}
\renewcommand{\arraystretch}{1.18}

\begin{tabularx}{\textwidth}{
>{\raggedright\arraybackslash}p{0.12\textwidth}
>{\raggedright\arraybackslash}X
>{\raggedright\arraybackslash}X
>{\centering\arraybackslash}p{0.13\textwidth}}
\toprule

\textbf{Variable} &
\textbf{Baseline Raymer} &
\textbf{Refitted formulation} &
\textbf{Refitted method} \\

\midrule

MTOW &
$\displaystyle
\frac{W_e}{W_0}=1.02W_0^{-0.06}
$ &
$\displaystyle
\frac{W_e}{W_0}=AW_0^B
$ &
Log--log LS \\

\addlinespace

Total thrust &
$\displaystyle
T=aM^CW_0
$,

$(a,C)=(0.244,0.341)$ (military),

$(0.267,0.363)$ (commercial)
&
$\displaystyle
T=aM^CW_0
$ &
Log--log LS \\

\addlinespace

Wing area &
$\displaystyle
S=
\frac{W_0}
{q_{\mathrm{cruise}}C_{L,\mathrm{eff}}},
\quad
q_{\mathrm{cruise}}
=\frac{1}{2}\rho_{\mathrm{cruise}}V^2
$,

$C_{L,\mathrm{eff}}=0.5$
&
$\displaystyle
S=
\frac{W_0}
{q_{\mathrm{cruise}}C_{L,\mathrm{eff}}}
$,

$C_{L,\mathrm{eff}}$ calibrated from data
&
Parameter estimate \\

\addlinespace

Fuselage length &
$\displaystyle
L=aW_0^b
$,

$(a,b)=(0.67,0.43)$ (jet),

$(0.23,0.50)$ (military)
&
$\displaystyle
L=aW_0^b
$ &
Log--log LS \\

\addlinespace

Aspect ratio &
$\displaystyle
AR_{\mathrm{eq}}
=aM_{\max}^{C}
$
&
$\displaystyle
AR=p+q\ln(R)
$
&
Linear LS \\

\addlinespace

Sweep angle &
$\displaystyle
\Lambda=f(M_{\mathrm{cruise}})
$
(piecewise)
&
$\displaystyle
\Lambda=p+qM
$
&
Linear LS \\

\addlinespace

Aircraft height &
$\displaystyle
H=0.28L_{\mathrm{fus}}
$
&
$\displaystyle
H=kL_{\mathrm{fus}}
$
&
Parameter estimate \\

\addlinespace

Fuselage width &
$\displaystyle
w=
\frac{
N_{\mathrm{seat,row}}w_{\mathrm{seat}}
+
N_{\mathrm{aisle}}w_{\mathrm{aisle}}
}{12}
+
\frac{t_{\mathrm{wall}}}{6}
$
&
$\displaystyle
w=p+qN_{\mathrm{cap}}
$
&
Linear LS \\

\addlinespace

Wing span &
$\displaystyle
b=\sqrt{AR\,S}
$
&
$\displaystyle
b=\sqrt{AR\,S}
$
&
Deterministic \\

\addlinespace

Engine count &
$\displaystyle
n=
\max\left(
n_{\mathrm{floor}},
\left\lceil
\frac{T_{\mathrm{TO}}}
{T_{\mathrm{eng,max}}}
\right\rceil
\right)
$
&
--- &
--- \\

\bottomrule
\end{tabularx}

\vspace{2pt}
\begin{flushleft}
\scriptsize
\textit{Note:}
LS denotes least squares.
Wing span is obtained geometrically from the corresponding aspect-ratio
and wing area estimates and is not independently fitted.
For the engine count baseline,
$T_{\mathrm{eng,max}}=150{,}000$ lbf and
$n_{\mathrm{floor}}=2$, 1, and 2 for applicable civil transport,
uninhabited, and military aircraft, respectively;
the military value is a benchmark specific assumption.
No refitted Raymer engine count model is defined;
a requirement space $k$-NN estimate is reported only as a supplementary
data driven reference.
\end{flushleft}

\end{table*}

\subsubsection{Purely data driven Method}
The data driven method estimates design variables from aircraft with similar mission requirements. Since the requirement values differ in units and numerical scales, directly computing Euclidean distances may disproportionately emphasize variables with larger numerical ranges. To ensure comparability across requirements, each of the five requirement values is standardized using the mean and standard  computed exclusively from the training data after exclusion of the evaluation target:
\begin{equation}
z_j =
\frac{x_j-\mu_{j,\mathrm{train}}}
{\sigma_{j,\mathrm{train}}},
\end{equation}
where $\mu_{j,\mathrm{train}}$ and $\sigma_{j,\mathrm{train}}$ denote the mean and standard deviation of the $j$th requirement value in the training data, respectively. Recomputing these statistics for each evaluation target ensures that information from the excluded target does not enter the distance calculation.

For a target requirement vector $\mathbf{x}^{*}$, the $k$-nearest neighbors ($k$-NN) method identifies the $k$ closest training aircraft using Euclidean distance in the standardized requirement space. Each continuous design variable is then estimated through an inverse-distance-weighted average:
\begin{equation}
\hat{y}\left(\mathbf{x}^{}\right)
=
\frac{
\displaystyle\sum_{i\in\mathcal{N}k(\mathbf{x}^{*})}
w_i y_i
}{
\displaystyle\sum{i\in\mathcal{N}_k(\mathbf{x}^{})}
w_i
},
\end{equation}
where
\begin{equation}
w_i =
\frac{1}{
\left\lVert
\mathbf{z}_i-\mathbf{z}^{}
\right\rVert_2+\varepsilon
}.
\end{equation}
Here, $\mathcal{N}_k(\mathbf{x}^{})$ denotes the set of the $k$ nearest neighbors of the target, and $\mathbf{z}_i$ and $\mathbf{z}^{}$ are the standardized requirement vectors of the $i$th training aircraft and the target aircraft, respectively. A small constant $\varepsilon = 10^{-9}$ is added to prevent division by zero.

For the integer-valued engine count variable, $n_{\mathrm{engines}}$, the prediction is obtained by majority voting among the same $k$ nearest neighbors:
\begin{equation}
    \hat{n}_{\mathrm{engines}}
    =
    \operatorname{mode}
    \left\{
        n_{\mathrm{engines},i}
        \mid
        i\in\mathcal{N}_k(\mathbf{x}^{*})
    \right\}.
\end{equation}
The parameter $k$ is treated as an explicit retrieval breadth parameter, analogous to \texttt{top\_k}, rather than as an implicit or hidden candidate cap. Unless otherwise specified, the default value is set to $k=5$.

\subsection{Results}
\subsubsection{In-Distribution Accuracy}
\label{subsec:indisACC}

\begin{figure*}[!t]
\centering
\includegraphics[width=0.98\linewidth]{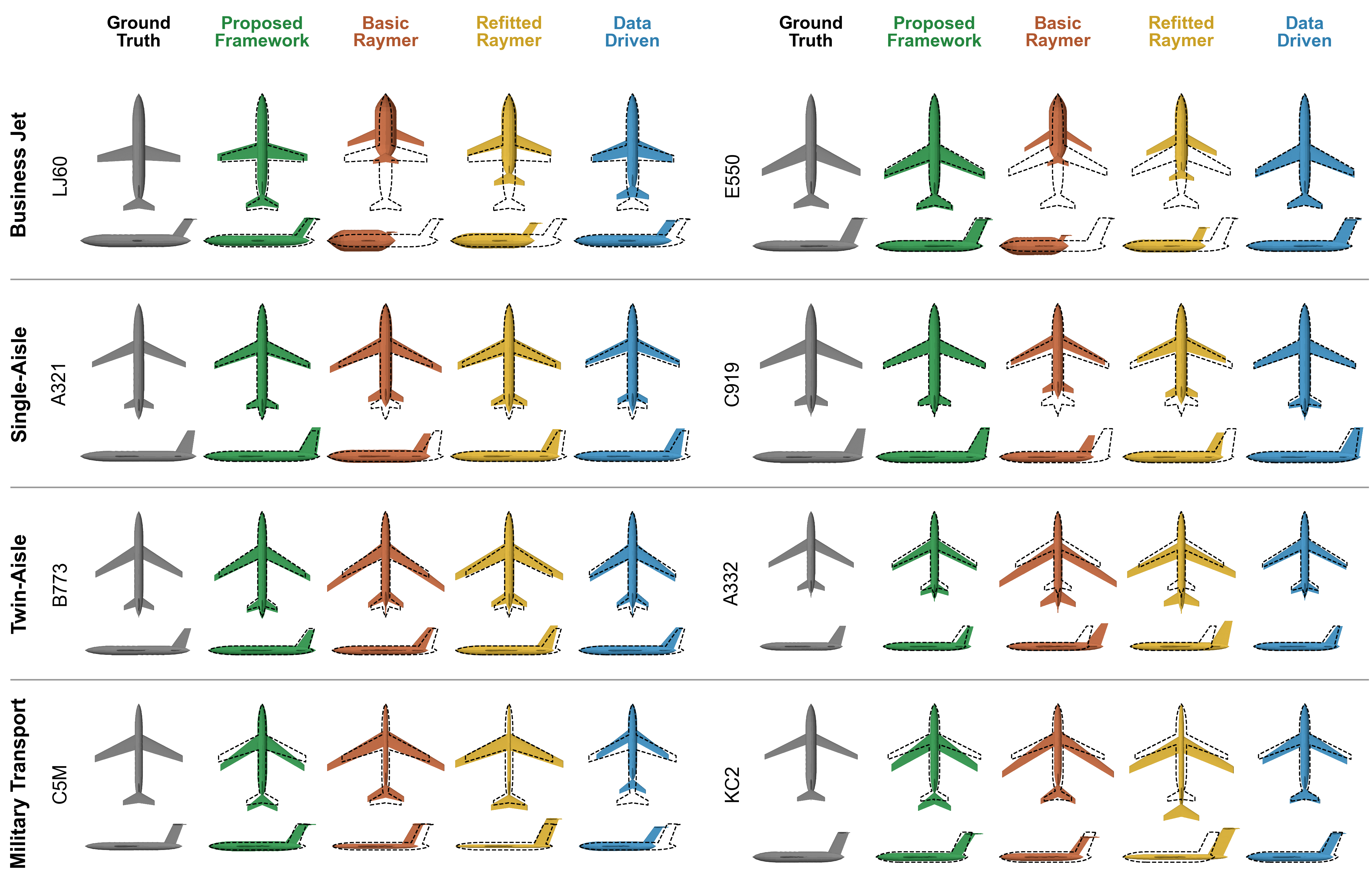}\
\caption{Visualization of aircraft geometries generated from the predictions of four methods for selected aircraft in the in-distribution (ID) benchmark. Two aircraft from each of the four categories are shown in top and side views, with dashed lines indicating the ground truth outlines. For the proposed framework, the prediction closest to the median predicted values across 30 trials is shown, and each aircraft is drawn to its own scale. The basic Raymer method generally exhibits the largest prediction errors in geometric design variables, followed by the refitted Raymer method, whereas the proposed framework and the data driven method both exhibit relatively low prediction errors, with the better performing method varying by aircraft.}\label{fig:CAD-ID}
\end{figure*}

\begin{figure*}[!t]
\centering
\includegraphics[width=0.98\linewidth]{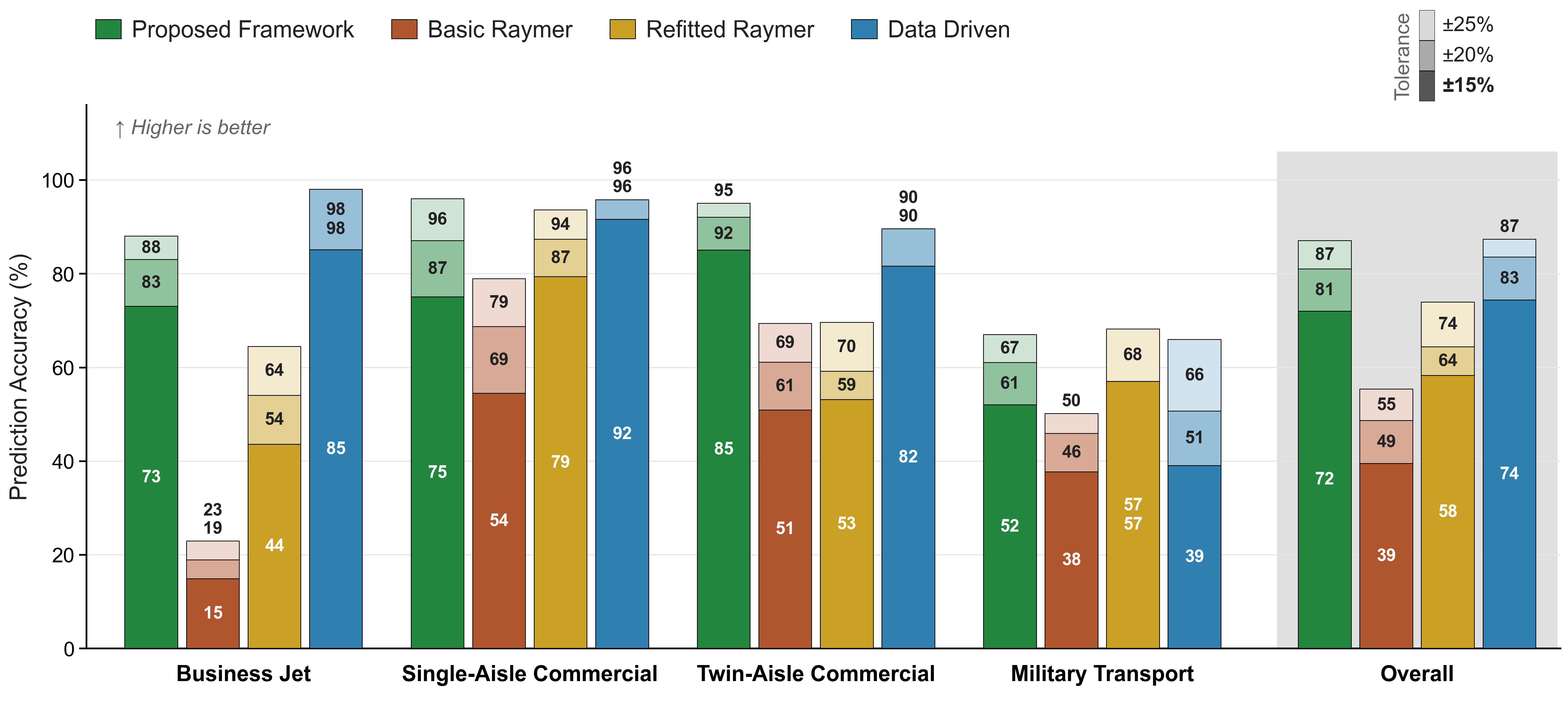}\
\caption{Comparison of prediction accuracy across four methods for the in-distribution (ID) benchmark. Prediction accuracy is evaluated at tolerances of $\pm$15\%, $\pm$20\%, and $\pm$25\% across four aircraft categories and the overall benchmark. The proposed framework achieves overall prediction accuracy comparable to that of the data driven method while consistently outperforming both Raymer based methods across all three tolerance levels.}\label{fig6}
\end{figure*}

The in-distribution results are presented in terms of prediction accuracy, comparative performance, and the influence of local reference density. For a qualitative comparison, Figure~\ref{fig:CAD-ID} illustrates the aircraft geometries reconstructed from the design variables predicted by each method for two representative aircraft from each category. As shown in Figure~\ref{fig6}, the overall prediction accuracy reached 72\%, 81\%, and 87\% within tolerances of \(\pm15\%\), \(\pm20\%\), and \(\pm25\%\), respectively. Across all three tolerance levels, twin-aisle commercial aircraft consistently exhibited the highest prediction accuracy, followed by business jets. Prediction accuracy was considerably lower for military transports, remaining at 67\% even at the widest tolerance.

\

The proposed framework consistently outperformed both Raymer methods, achieving lower mean prediction errors than basic Raymer for 19 of the 20 scoreable targets and refitted Raymer for 17. Its overall performance was comparable to that of the data driven method, with lower errors for 13 targets. The median errors were 9.6\% for the proposed framework, 11.1\% for the data driven method, 21.3\% for refitted Raymer, and 25.8\% for basic Raymer. As shown in Table~\ref{tab:result1}, the two methods exhibited similar performance for military and commercial transports, with slightly lower mean errors for the proposed framework in both classes. For business jets, the data driven method achieved the lowest mean error.

\begin{figure}[!b]
\centering
\includegraphics[width=0.98\linewidth]{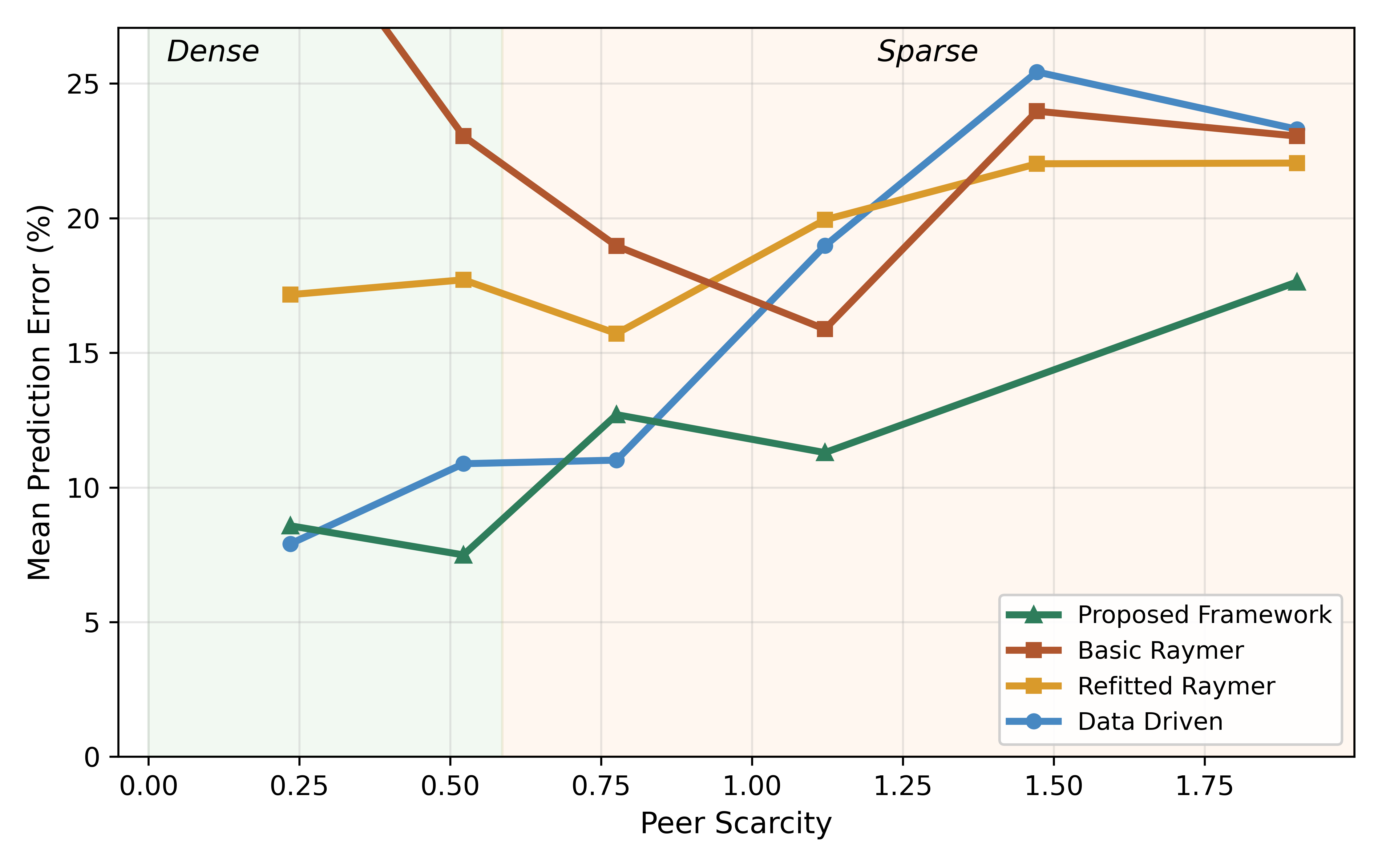}
\caption{Mean prediction error versus peer scarcity within the ID benchmark. peer scarcity is defined as the distance from each benchmark target to its nearest reference aircraft in the requirement space, with larger values indicating weaker local reference support.}\label{fig7}
\end{figure}

To further examine the variation observed across the same benchmark, Figure~\ref{fig7} relates prediction error to the distance between each target and its nearest known aircraft in the requirement space. The resulting peer scarcity is used as an indicator of local reference density, with smaller values corresponding to more closely matched reference aircraft and larger values corresponding to sparser regions of the reference library.

At small peer scarcity values, the data driven method and the proposed framework exhibit comparable errors, with the data driven method showing particularly low errors for several business jet and commercial aircraft targets. As the peer scarcity increases, however, the error of the data driven method grows more rapidly, whereas the proposed framework shows a more gradual increase. The refitted Raymer method generally exhibits larger errors across much of the evaluated peer scarcity range. These trends are consistent with the differences among aircraft types reported in Table~\ref{tab:result1} and provide a complementary perspective on relative performance with respect to reference-data density.

\begin{table}[t]
\centering
\footnotesize
\caption{Comparison of the proposed framework with competing
baseline methods in terms of prediction error (\%).
Values represent class-wise means and the overall median
across all 20 targets.
The proposed framework outperforms all baseline methods,
including the data driven method, in overall median error.}
\label{tab:result1}
\begin{tabular}{lcccc}
\toprule
Class & Proposed & Basic & Refitted & Data \\
      & Framework & Raymer & Raymer & Driven \\
\midrule
Business jets (5)      & 10.3 & 42.1 & 21.1 & \textbf{7.9} \\
Commercial (10)       & \textbf{7.9} & 19.8 & 15.8 & 8.7 \\
Military transport (5)& \textbf{15.7} & 21.4 & 20.2 & 17.0 \\
\midrule
Combined median (20)  & \textbf{9.6} & 25.8 & 21.3 & 11.1 \\
\bottomrule
\addlinespace[2pt]
\multicolumn{5}{r}{\scriptsize\textit{Lower is better.}} \\
\end{tabular}
\end{table}

\

\subsubsection{Out-of-Distribution Accuracy}
\label{subsec:outdisACC}

\begin{figure}[!b]
\centering
\includegraphics[width=0.98\linewidth]{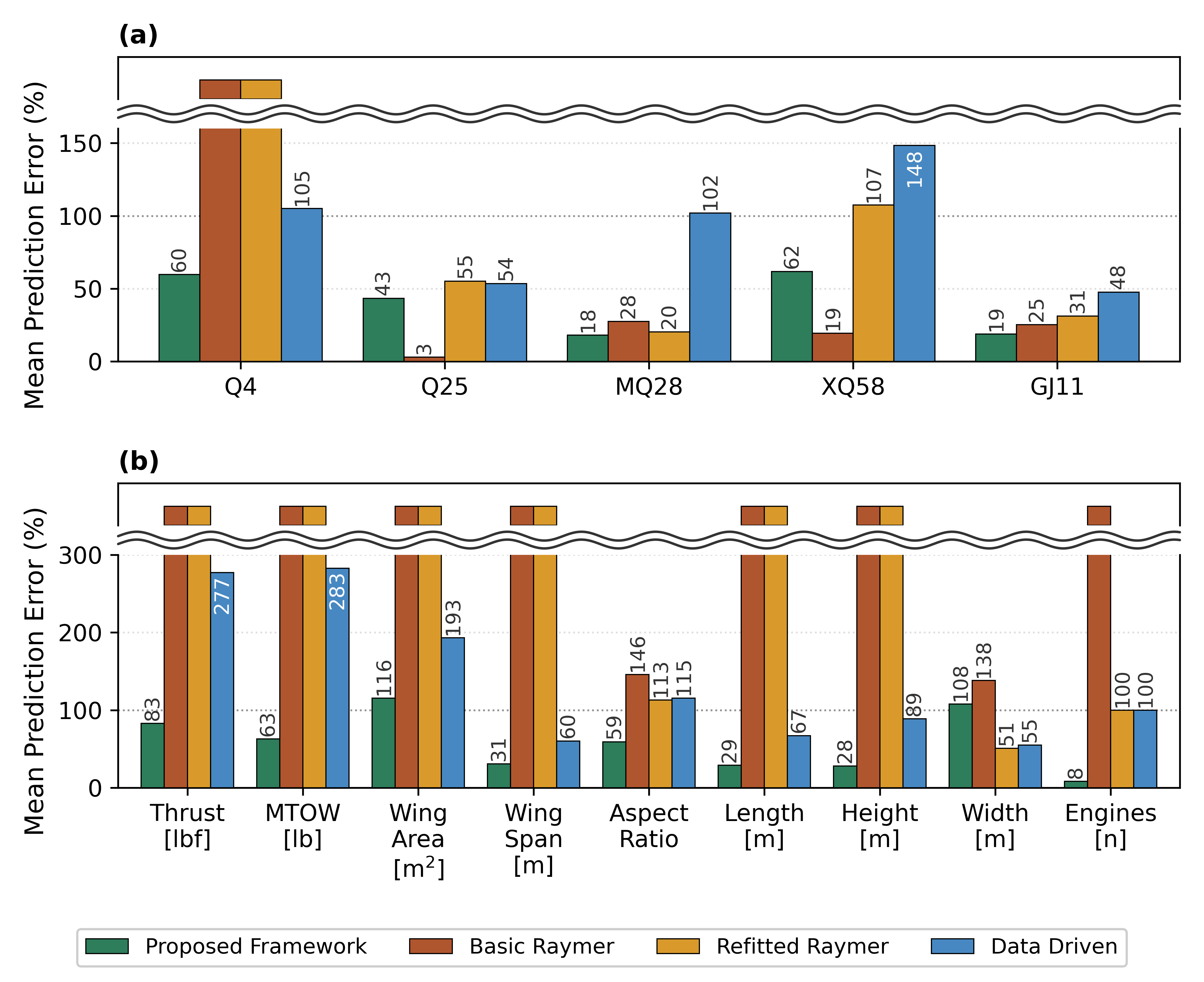}
\caption{Prediction errors of four methods on the out-of-distribution (OOD) UAV benchmark. (a) Mean prediction errors for each UAV averaged across design variables. (b) Mean prediction errors for each design variable averaged across UAVs. The data driven model exhibits substantial error amplification for several OOD targets and design variables, whereas the proposed framework limits extreme prediction errors in these cases, despite remaining inaccuracies in certain predictions.}\label{fig:h2h}
\end{figure}

Compared with the ID benchmark, all evaluated methods exhibited higher prediction errors for OOD targets, although the magnitude of the increase varied across methods and aircraft. As shown in Figure~\ref{fig:h2h}(a), the proposed HoQ-based framework achieved the lowest prediction error for three of the five UAV targets and consistently yielded lower errors than both the refitted Raymer and data driven methods across all five targets. The basic Raymer method achieved the lowest prediction errors for Q25 and XQ58, whereas both Raymer based methods exhibited exceptionally large errors for Q4.

The data driven method, which achieved performance comparable to that of the proposed framework in the ID benchmark, exhibited higher prediction errors than the proposed framework across all five OOD targets.

As shown in Figure~\ref{fig:h2h}(b), the proposed framework achieved the lowest mean prediction error for eight of the nine evaluated design variables. Sweep angle was excluded from the OOD error evaluation because percentage errors are undefined when the reference value is zero. Particularly large differences were observed for thrust, MTOW, and wing area, for which both Raymer based methods produced exceptionally high prediction errors. Among the predictions generated by the proposed framework, wing area, fuselage width, and thrust exhibited the largest mean errors. Fuselage width was the only variable for which the refitted Raymer and data driven methods achieved lower mean prediction errors than the proposed framework. 

\subsubsection{Consistency Analysis}
\paragraph{Relation Scoring Agent}

\begin{figure}[!t]
\centering
\includegraphics[width=0.98\linewidth]{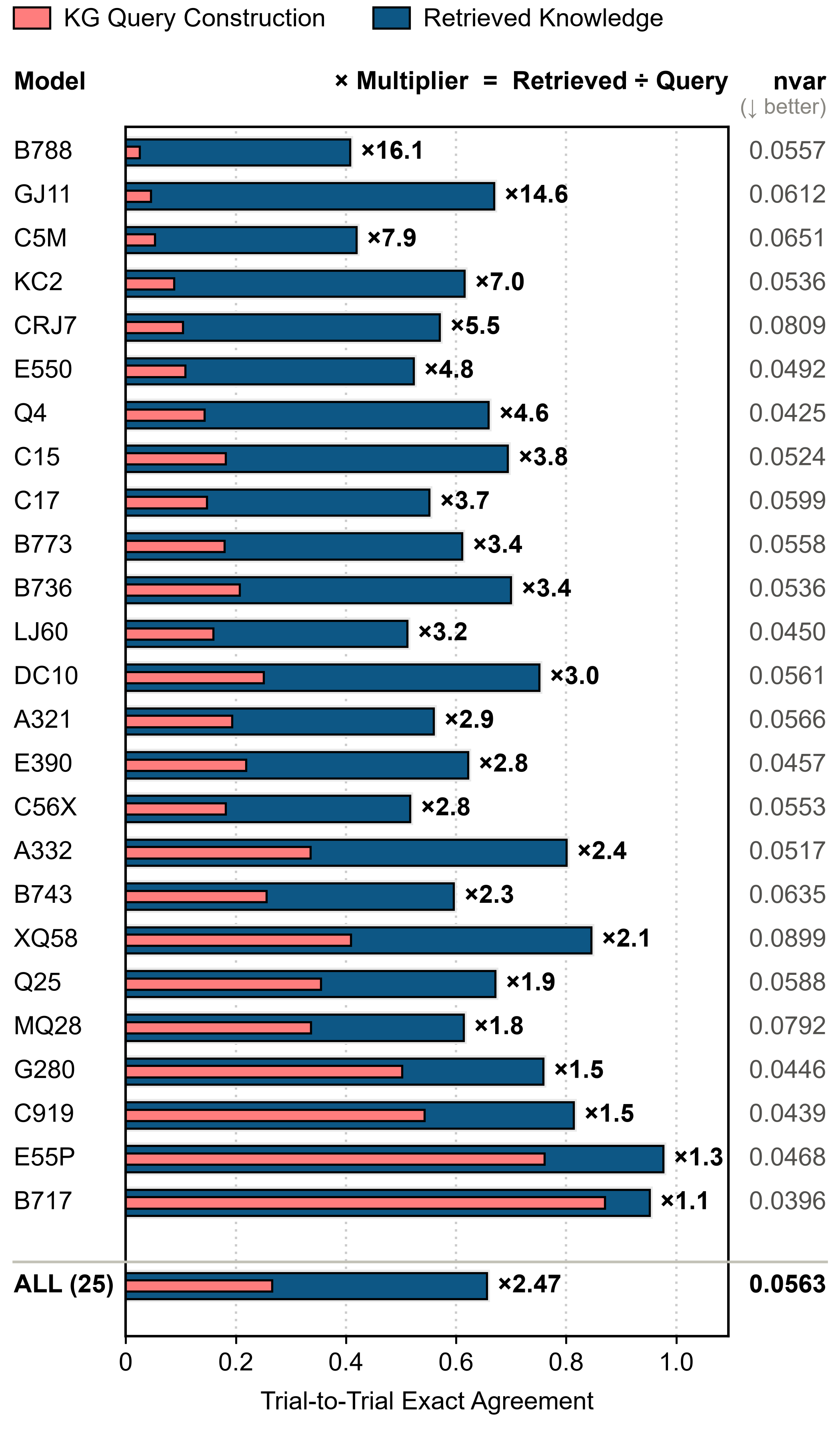}
\caption{Trial-to-trial consistency of KG query construction, retrieved knowledge, and final relation scores across 25 aircraft. KG query construction and retrieved knowledge correspond to the respective stages illustrated in Figure~\ref{fig2}. Multipliers represent the ratio of retrieval to query exact-match rates. The consistently higher agreement rates of retrieved knowledge across all aircraft demonstrate the ability of KG-based retrieval to mitigate variability in query construction. Normalized variance (nvar) quantifies the variability of final relation scores across repeated trials, with lower values indicating greater stability.}\label{fig:relation_consistency}
\end{figure}

Across the 25 benchmark targets, the retrieved graph paths were consistently more stable than the corresponding LLM generated retrieval queries summarized from the input information. As shown in Figure~\ref{fig:relation_consistency}, the consistency multiplier exceeded 1.0 for every target, ranging from approximately 1.1 to 16.1, with an overall multiplier of 2.47. A larger multiplier indicates a greater relative increase in consistency from query generation to graph retrieval. The largest gains occurred for targets with low query exact-match rate, demonstrating that retrieval effectively stabilized graph path selection despite substantial variations in query formulation. In contrast, targets that were already highly consistent at the query stage showed smaller multipliers, reflecting the smaller amount of upstream variation available to be stabilized during retrieval.

The increased retrieval consistency was accompanied by low normalized variance in the final relation scores across the benchmark set. Thus, variation in the LLM generated queries did not propagate proportionally to either the retrieved graph paths or the final relationship assessment. Together, the relative increase in consistency at the retrieval stage, the high Jaccard similarity of the retrieved paths, and the low variance of the resulting relation scores indicate that the GraphRAG stage acted as a stabilizing layer between query generation and final relation scoring.

\begin{figure}[!t]
\centering
\includegraphics[width=0.98\linewidth]{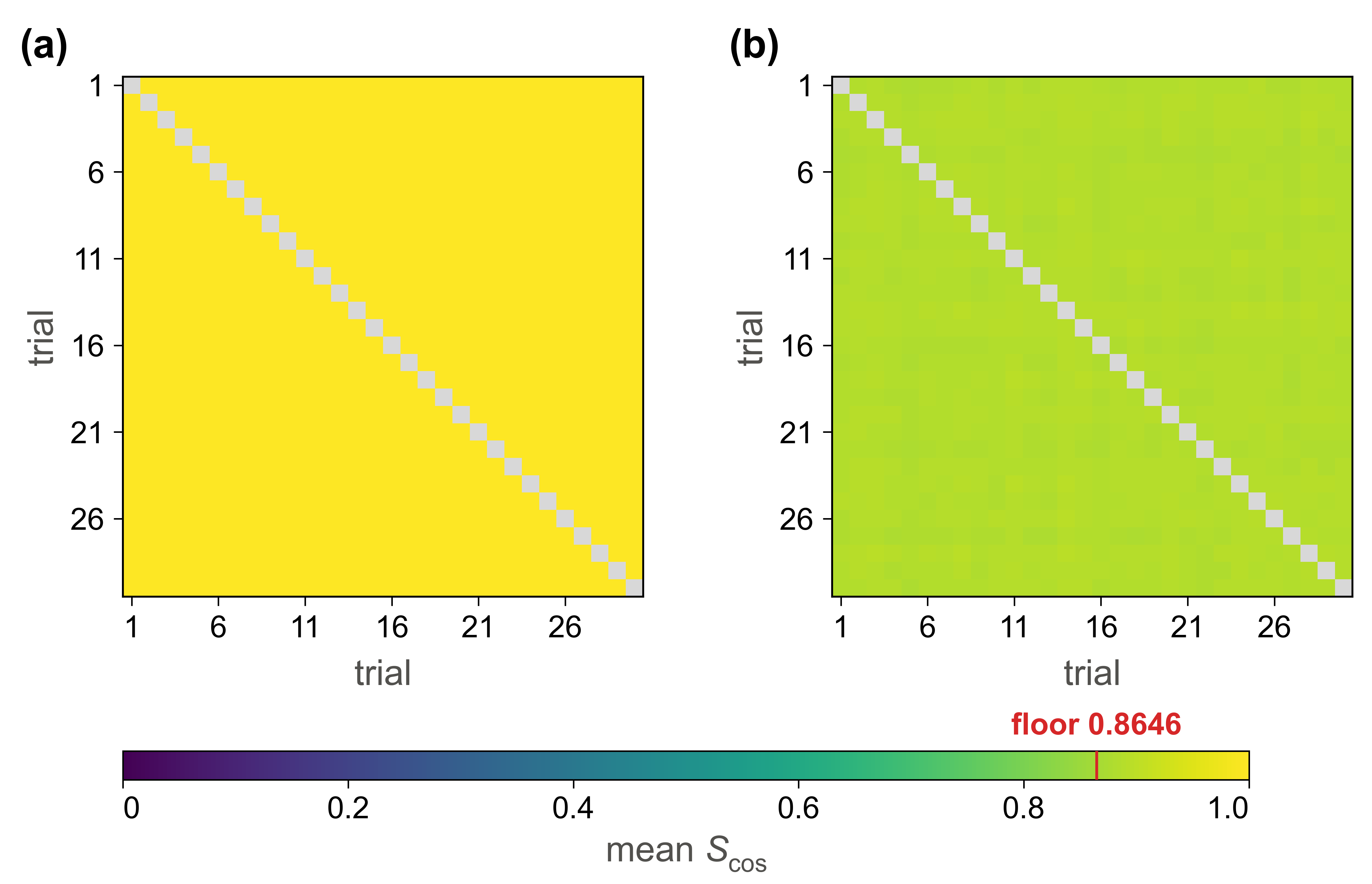}
\caption{Pairwise consistency of knowledge retrieval and reasoning outputs across 30 repeated trials. (a) Retrieval consistency and (b) reasoning consistency are evaluated using pairwise cosine similarity between outputs from different trials. Retrieval results exhibit nearly identical representations across trials, while reasoning outputs show minor variations but maintain high similarity, with a minimum cosine similarity of 0.8646.}\label{fig:design_consistency}
\end{figure}

\paragraph{Design Agent}
The Design Agent exhibited consistently high pairwise cosine similarity across repeated runs for both the retrieval and reasoning stages. As shown in Figure~\ref{fig:design_consistency}, most pairwise comparisons remain concentrated near the upper end of the similarity range, indicating that the retrieved design context and the subsequent reasoning outputs were semantically stable across repeated executions.

The similarly high consistency observed at both stages suggests that minor variations across repeated runs did not substantially alter the contextual grounding or overall reasoning flow of the Design Agent. Thus, although the generated expressions were not necessarily identical across trials, the agent maintained a consistent interpretation of the retrieved knowledge and a stable reasoning trajectory toward the final design decision.

\section{Ablation Study} \label{sec:ablation}

To evaluate the contributions of the retrieval architecture and individual agents to the predictive performance of the proposed 
framework, two categories of ablation experiments were conducted: Retrieval Architecture Ablation and Agent Ablation. The former 
examines the influence of different knowledge retrieval strategies, whereas the latter evaluates the contributions of individual agents within the multi-agent framework.
\subsection{Experimental Setup}
Both ablation experiments were conducted using a common subset of 13 benchmark targets. For the ID evaluation, eight aircraft were selected from the original 20 benchmark targets, with two aircraft representing each of the four aircraft categories. For the OOD evaluation, all five UAV targets were included. The same benchmark targets, design variables, underlying LLM, and evaluation 
procedure were maintained across all ablation configurations to ensure comparability.

The Full Framework, incorporating graph based knowledge retrieval and all four agents, served as the reference configuration. Performance was evaluated in terms of prediction accuracy, including performance deviation, with consideration of prediction stability and completeness, following the procedures described in Sections ~\ref{sec:accuracy_met} and~\ref{sec:comparative}. Each configuration was evaluated over 30 independent trials per benchmark target to account for run-to-run variability in LLM-generated predictions.

\subsubsection{Retrieval Architecture Ablation}

To examine the contribution of graph based knowledge retrieval, three retrieval configurations were compared: Graph RAG, Vector RAG, and No Retrieval. These configurations differ in how external domain knowledge is accessed and provided to the design-generation process.

The GraphRAG configuration corresponds to the original Full Framework, which utilizes graph based retrieval to access structured domain knowledge and its associated relationships. The VectorRAG configuration replaces graph based retrieval with embedding similarity based retrieval, allowing relevant knowledge to be retrieved without explicitly traversing graph relationships. The No Retrieval configuration disables external knowledge retrieval, relying on the underlying LLM and the remaining framework components to generate design variables.

All three configurations retained the same multi-agent architecture and sequential design generation procedure. This experimental design isolates the influence of the knowledge retrieval strategy while preserving the remaining components of the proposed framework. Prediction errors were evaluated for each benchmark target under the three configurations and compared with the GraphRAG configuration using the common evaluation procedure.

\subsubsection{Agent Ablation}

To assess the contributions of individual agents, ablation experiments were conducted on two components of the proposed four-agent framework, the Aircraft Library Agent and the Relation Scoring Agent. The Prompt Interpreter and the Design Agent were retained because they are responsible for interpreting stakeholder requirements and determining design variables, respectively. Disabling either agent would prevent the framework from generating design outputs.

In the Aircraft Library Agent ablation, access to reference aircraft specifications was disabled to evaluate their contribution to prediction accuracy. In the Relation Scoring Agent ablation, two configurations were evaluated separately. First, the Relation Ranking function was disabled to assess the contribution of relationship prioritization. Second, the Relation Matrix generation function was disabled to examine the role of explicitly assessing relationships between customer requirements and design variables in the design process.

\subsection{Results}
\subsubsection{Retrieval Architecture Ablation}

The effect of knowledge retrieval architecture on prediction performance was examined to assess the contribution of graph based knowledge retrieval within the proposed framework. The results reveal different performance trends between ID and OOD targets.

\begin{figure}[!t]
\centering
\includegraphics[width=0.98\linewidth]{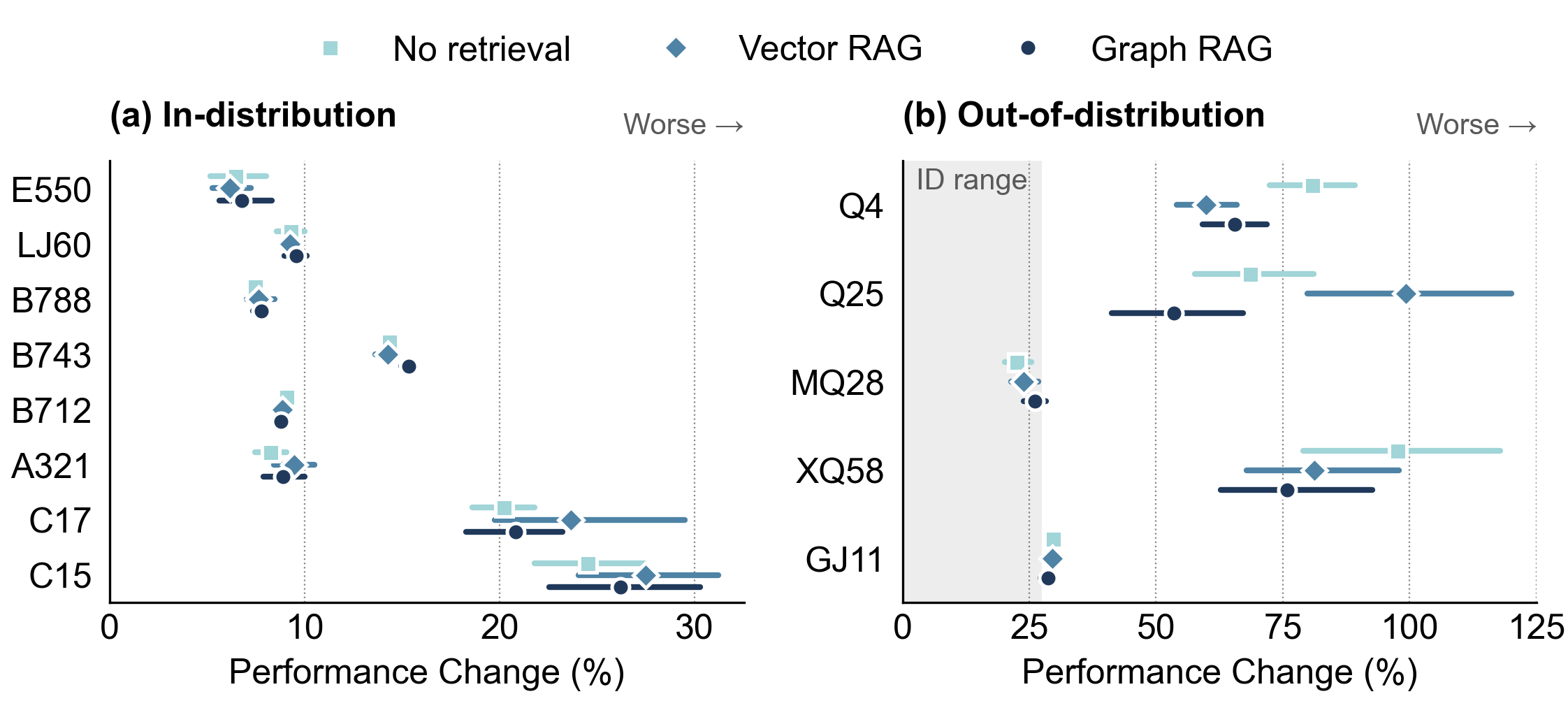}
\caption{ Effects of retrieval architecture on performance change in the ablation study. Performance change are compared across GraphRAG, VectorRAG, and No Retrieval for (a) ID aircraft and (b) OOD aircraft. GraphRAG generally achieves lower prediction errors across both ID and OOD aircraft, with particularly pronounced improvements for several OOD targets.}\label{fig:rag_type_ablation}
\end{figure}

For ID targets, the three retrieval configurations exhibited generally comparable prediction errors, with relatively small differences across most targets. As shown in Figure~\ref{fig:rag_type_ablation}(a), no single retrieval configuration consistently achieved the lowest performance change across all eight targets.

For OOD targets, more pronounced differences were observed among the retrieval configurations. GraphRAG achieved lower mean prediction errors than No retrieval for four of the five targets, with particularly large reductions observed for Q4, Q25, and XQ58. GraphRAG also achieved lower prediction errors than VectorRAG for three of the five OOD targets, with the largest difference observed for Q25, as shown in Figure~\ref{fig:rag_type_ablation}(b).

These results suggest that the benefits of graph based knowledge retrieval become more apparent under unfamiliar design conditions. Although its effectiveness remains target-dependent, GraphRAG may provide greater benefits when relevant aircraft examples are limited in the reference dataset.

\subsubsection{Agent Ablation}

\begin{figure}[!t]
\centering
\includegraphics[width=0.98\linewidth]{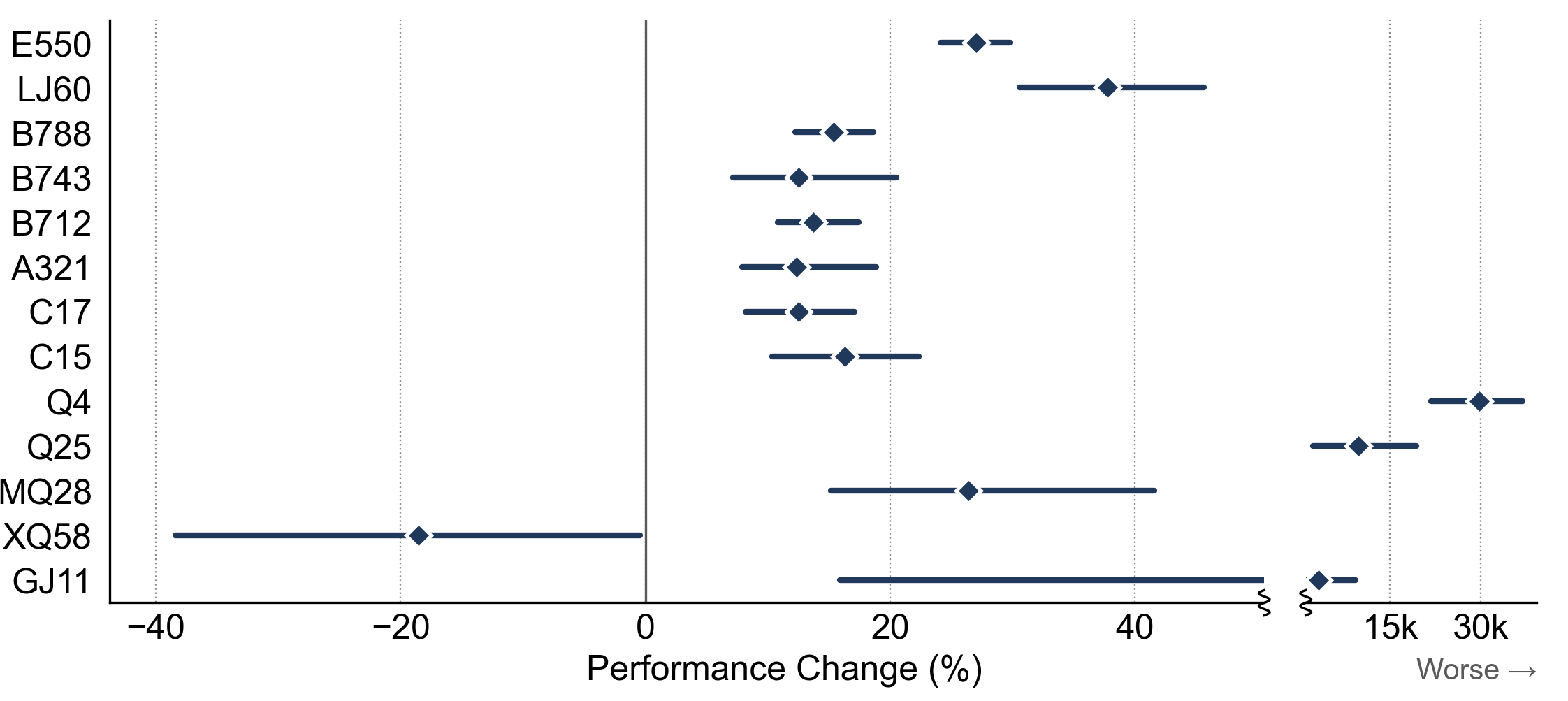}
\caption{Effect of aircraft library removal on performance changes across eight ID and five OOD aircraft. Peformance change are measured  relative to the full framework, with positive values indicating increased prediction errors following library removal. Most targets exhibit higher errors, while several OOD aircraft show extreme error amplification, highlighting the contribution of the aircraft library to predictive performance.}\label{fig:component_ablation_libraryOnly}
\end{figure}

The effects of component removal varied considerably across the three ablation configurations, as shown in Table~\ref{tab:component_ablation}. The removal of the Aircraft Library resulted in the most pronounced prediction degradation, with statistically significant deterioration across all evaluated metrics for both ID and OOD targets. For ID targets, the mean prediction error increased by 142\%, accompanied by substantial increases in gross error frequency, prediction error standard deviation, and missing predictions. For OOD targets, extreme prediction errors were observed, primarily attributable to the misinterpretation of aircraft height as service ceiling for Q4, Q25, and GJ11. The median prediction error also increased significantly by 20.4\%, indicating a broader deterioration in prediction performance. Prediction errors increased for all eight ID targets and four of the five OOD targets, with XQ58 being the only exception, as shown in Figure~\ref{fig:component_ablation_libraryOnly}.

The effects of Relation Ranking removal were limited for ID targets. For OOD targets, however, its removal led to a consistent deterioration across all evaluated metrics, including a 12.3\% increase in mean prediction error and a 33.9\% increase in missing predictions. Although the corresponding confidence intervals included zero, these trends suggest a potential contribution of Relation Ranking to prediction robustness under unfamiliar design conditions.

The effects of Relation Matrix removal were more evident in prediction completeness than in numerical accuracy. For ID targets, the proportion of missing predictions increased significantly from 3.5\% to 5.3\%, corresponding to a relative increase of 51.2\%. The slight decrease in prediction errors was attributable to the omission of variables that were difficult to predict. These results demonstrate that the Relation Matrix contributes to the completeness of the generated design variables.

\begin{table*}[b]
\centering
\caption{Agent ablation results for ID and OOD targets.
Values are averaged across targets, with 30 trials per target.
The second line indicates the relative change (\%) from the Full Framework.
Bold values denote the reference configuration.}
\label{tab:component_ablation}

\renewcommand{\arraystretch}{1.25}
\small

\begin{tabular*}{\textwidth}{@{\extracolsep{\fill}}lcccc@{}}
\toprule
Metric
& \textbf{Full Framework}
& \makecell{Aircraft Library\\Removed}
& \makecell{Relation Ranking\\Removed}
& \makecell{Relation Matrix\\Removed} \\
\midrule

\multicolumn{5}{@{}l}{\textit{In-Distribution (8 targets)}} \\
\addlinespace[3pt]

Mean prediction error (\%)
& \textbf{13.0}
& \makecell{31.5\\\scriptsize $+142\%$}
& \makecell{13.0\\\scriptsize $-0.2\%$}
& \makecell{12.8\\\scriptsize $-1.6\%$} \\

Median prediction error (\%)
& \textbf{10.5}
& \makecell{24.7\\\scriptsize $+136\%$}
& \makecell{10.5\\\scriptsize $-0.1\%$}
& \makecell{10.2\\\scriptsize $-3.1\%$} \\

Gross errors $>50\%$ (\% of variables)
& \textbf{2.3}
& \makecell{23.0\\\scriptsize $+919\%$}
& \makecell{2.4\\\scriptsize $+7.0\%$}
& \makecell{1.9\\\scriptsize $-17.1\%$} \\

Prediction error standard deviation (\%)
& \textbf{3.6}
& \makecell{13.1\\\scriptsize $+259\%$}
& \makecell{3.8\\\scriptsize $+5.2\%$}
& \makecell{3.4\\\scriptsize $-6.8\%$} \\

Missing predictions (\% of variables)
& \textbf{3.5}
& \makecell{9.1\\\scriptsize $+162\%$}
& \makecell{3.2\\\scriptsize $-9.3\%$}
& \makecell{5.3\\\scriptsize $+51.2\%$} \\

\midrule

\multicolumn{5}{@{}l}{\textit{Out-of-Distribution (5 targets)}} \\
\addlinespace[3pt]

Mean prediction error (\%)
& \textbf{50.0}
& \makecell{8,563$^{\dagger}$\\\scriptsize $+17{,}043\%$}
& \makecell{56.1\\\scriptsize $+12.3\%$}
& \makecell{51.1\\\scriptsize $+2.4\%$} \\

Median prediction error (\%)
& \textbf{38.0}
& \makecell{45.8\\\scriptsize $+20.4\%$}
& \makecell{38.8\\\scriptsize $+2.0\%$}
& \makecell{40.0\\\scriptsize $+5.2\%$} \\

Gross errors $>50\%$ (\% of variables)
& \textbf{31.6}
& \makecell{40.6\\\scriptsize $+28.8\%$}
& \makecell{35.0\\\scriptsize $+10.9\%$}
& \makecell{32.9\\\scriptsize $+4.4\%$} \\

Prediction error standard deviation (\%)
& \textbf{21.9}
& \makecell{12,751$^{\dagger}$\\\scriptsize $+58{,}101\%$}
& \makecell{24.1\\\scriptsize $+9.8\%$}
& \makecell{24.9\\\scriptsize $+13.5\%$} \\

Missing predictions (\% of variables)
& \textbf{3.5}
& \makecell{11.6\\\scriptsize $+227\%$}
& \makecell{4.7\\\scriptsize $+33.9\%$}
& \makecell{4.3\\\scriptsize $+22.8\%$} \\

\bottomrule
\end{tabular*}

\vspace{3pt}
\begin{minipage}{\textwidth}
\footnotesize
$^{\dagger}$ Extreme errors are dominated by aircraft
height being predicted as service ceiling (Q4, Q25, GJ11).
\end{minipage}

\end{table*}

\section{Framework Evaluation with Commercial LLMs} \label{sec:commercial}
\subsection{Experimental Setup}
To evaluate the utility of the proposed framework with commercial LLMs, the underlying local LLM (GPT-OSS-20B) was replaced with commercial API-based LLMs. The framework architecture was retained, and performance were evaluated using the metrics and statistical analysis procedure defined in Section~\ref{sec:accuracy_met} and~\ref{sec:comparative}.

Commercial LLMs may possess extensive prior knowledge of existing aircraft through pre-training or have access to external information through search capabilities. Consequently, prediction performance may be influenced by the recall of existing aircraft specifications rather than independent conceptual design reasoning. Although the influence of such knowledge cannot be completely eliminated, the benchmark was designed to minimize its potential impact within experimentally controllable limits.

To this end, preliminary one-shot prompting experiments were conducted by progressively increasing the restrictions on the use of existing aircraft specifications. The prompting restrictions were empirically refined until further tightening yielded no substantial changes in prediction performance. Three representative prompting configurations, namely Basic, Loose, and Strict, are presented in Table~\ref{tab:oneshot_comparison}, along with their corresponding prediction errors and standard deviation of these errors.

For Opus 5.5, the native prediction error increased from 6.1\% under the Basic prompt to 9.2\% under the Loose prompt, and changed only marginally to 9.7\% under the Strict prompt. The initial increase indicates that unrestricted predictions draw on recalled specifications, while the saturation between the Loose and Strict prompts indicates that further tightening has little additional effect. The Strict prompt was therefore adopted as the condition with restricted recall, under which the contribution of the framework can be evaluated while limiting the potential influence of specification recall. The Basic prompt was retained as an unrestricted reference condition.

Equivalent levels of prompting restrictions were subsequently incorporated into the prompts used for API calls within the proposed framework, establishing comparable evaluation conditions between native LLMs and framework-assisted design. Native LLM predictions without the proposed framework served as the reference configuration for each prompting condition.

\begin{table}[t]
\centering
\caption{Effect of one-shot prompting strategies on commercial LLM performance.}
\label{tab:oneshot_comparison}

\fontsize{9}{10.5}\selectfont
\renewcommand{\arraystretch}{1.1}
\setlength{\tabcolsep}{3pt}

\begin{tabular*}{\columnwidth}{
@{\extracolsep{\fill}}
p{0.18\columnwidth}
p{0.76\columnwidth}
@{}
}
\toprule
\multicolumn{2}{@{}l}{
\textbf{(a) One-shot prompting configurations}
} \\
\midrule
\textbf{Strategy} & \textbf{Prompt characteristics} \\
\midrule
Basic &
Standard conceptual design instructions without
restrictions on existing aircraft knowledge. \\

Loose &
Discourages identifying or copying existing
aircraft specifications. \\

Strict &
Prohibits recalling or using existing aircraft
specifications and requires independent
conceptual sizing. \\
\bottomrule
\end{tabular*}

\vspace{3mm}

\begin{tabular*}{\columnwidth}{@{\extracolsep{\fill}}lrrrrrr@{}}
\toprule
\multicolumn{7}{@{}l}{\textbf{(b) Prediction performance}} \\
\midrule
 & \multicolumn{3}{c}{Mean prediction error (\%)}
 & \multicolumn{3}{c}{Prediction error SD (\%)} \\
\cmidrule(lr){2-4}
\cmidrule(lr){5-7}
\textbf{Model} &
\textbf{Basic} & \textbf{Loose} & \textbf{Strict} &
\textbf{Basic} & \textbf{Loose} & \textbf{Strict} \\
\midrule
Opus 5.5   & 6.1  & 9.2  & 9.7  & 1.6 & 2.5 & 2.3 \\
Sonnet 5.5 & 9.2  & 13.5 & 15.3 & 3.4 & 3.7 & 4.6 \\
Haiku 5.5  & 18.2 & 32.4 & 23.3 & 7.5 & 9.0 & 8.5 \\
\bottomrule
\end{tabular*}

\end{table}

\subsection{Results}

The corresponding prediction errors and performance changes across ID and OOD targets are summarized in Table~\ref{tab:basic_strict}. Under the Basic condition, the framework achieved a mean prediction error of 3.51\% for ID targets, comparable to 3.57\% obtained by the native LLM. For OOD targets, the framework exhibited a higher error of 11.38\%, compared with 10.20\% for the native LLM. Across all 13 targets, the mean prediction error increased from 6.12\% to 6.54\% with framework integration. The 95\% bootstrap confidence intervals of the performance changes included zero in all three target groups.

Under the Strict condition, the framework reduced the mean prediction error for ID targets from 7.86\% to 5.99\%, corresponding to a prediction error reduction of 23.8\%, with a 95\% bootstrap confidence interval of $-28.3\%$ to $-19.5\%$. For OOD targets, the mean prediction error increased from 12.61\% to 14.19\%. Across all benchmark targets, the mean prediction error decreased from 9.69\% to 9.14\%, corresponding to a relative reduction of 5.6\%. However, the confidence intervals of the performance changes for both OOD and overall results included zero. Overall, the proposed framework improved the predictive performance of the commercial LLM for ID targets when knowledge recall was restricted, whereas no improvement was observed for OOD targets under either prompting condition.

\begin{table}[b]
  \centering
    \caption{Mean prediction error (\%) against reference data, averaged per target (lower is better).
    The Strict condition was introduced to assess the effectiveness of the framework while suppressing the potential recall of existing aircraft specifications.
   Performance changes indicate the percentage change in error with the framework compared to without it.}
  \label{tab:basic_strict}

  \fontsize{7.5pt}{9pt}\selectfont
  \setlength{\tabcolsep}{2pt}
  \renewcommand{\arraystretch}{1.15}

\begin{tabularx}{\columnwidth}{@{}l>{\raggedright\arraybackslash}Xlccc@{}}
    \toprule
    Model & Condition & Configuration & ID (8) & OOD (5) & All (13) \\
    \midrule
    \multirow{6}{*}{Opus 5.5}
      & Basic & Without framework & 3.57 & 10.20 & 6.12 \\
      & (recall allowed)
      & With framework & 3.51 & 11.38 & 6.54 \\
      & & Performance change & $-1.7\%$ & $+11.6\%$ & $+6.8\%$ \\
    \cmidrule(l){2-6}
      & Strict & Without framework & 7.86 & 12.61 & 9.69 \\
      & (recall suppressed)
      & With framework & \textbf{5.99} & 14.19 & \textbf{9.14} \\
      & & Performance change & $\mathbf{-23.8\%}$ & $+12.5\%$ & $-5.6\%$ \\
    \bottomrule
\end{tabularx}
\end{table}

\section{Discussion}\label{sec:discus}

The benchmark and ablation results reveal distinct performance characteristics across different design regimes and framework configurations. The following discussion examines the influence of reference aircraft availability, the contributions of individual framework components, historical design context, and the effectiveness of the framework across different LLMs.

\subsection{In-Distribution Performance}\label{subsec:iDP}

ID performance indicates that the proposed framework remains competitive across aircraft categories, while its relative advantage changes with the structure of the local reference space.

For commercial transports, the framework performs comparably to the data driven method and maintains a clear advantage over the Raymer based methods. Business jets show a somewhat different pattern, with the data driven method performing better in several cases. This behavior is consistent with the strong family similarity commonly observed within business jet designs, where closely related aircraft provide highly informative local references and direct interpolation can therefore be particularly effective.

Military transports present a different regime. Aircraft in this category are often developed around highly specific operational requirements, resulting in substantial variation even among aircraft that may appear similar in a reduced requirement space. Their design relationships are therefore more difficult to capture through numerical proximity alone. The stronger performance of the proposed framework in this group suggests that integrating multiple requirement relationships through the HoQ provides useful additional context when no single local similarity measure adequately represents the design case.

The peer scarcity analysis further supports this interpretation. At small peer scarcity values, the framework and the data driven method show comparable performance, indicating that direct interpolation is highly effective when closely matched references are available. As the peer scarcity increases, however, the error of the data driven method grows more rapidly, while the framework shows a more gradual degradation. This suggests that the framework is less dependent on the presence of a single strong numerical analogue and can instead combine information from multiple retrieved references and design relationships.

The agent ablation results provide further insight into this behavior. Removing the Aircraft Library substantially increased prediction errors across all ID targets, confirming the importance of existing aircraft data in design variable estimation. Although removing the Relation Matrix had little effect on numerical accuracy, it significantly increased the proportion of missing predictions. These results suggest that the reference aircraft provide the primary basis for numerical estimation, while the HoQ contributes to organizing the relationships between requirements and design variables and maintaining the completeness of the resulting design.

The Raymer based methods show a different pattern. Their competitive performance in a small number of cases appears to be associated with individual variables that follow the underlying empirical relationships particularly well, rather than with consistently superior performance at the aircraft level. Their overall performance therefore remains less competitive than both the proposed framework and the data driven method.

It should also be noted that the peer scarcity represents distance only within the defined requirement space. It does not fully capture differences in configuration, design philosophy, or other latent characteristics that may distinguish otherwise nearby aircraft. The peer scarcity should therefore be interpreted as an indicator of local reference density rather than as a complete measure of aircraft similarity.

Overall, the ID results suggest that the proposed framework and the data driven method provide similar levels of prediction accuracy when suitable reference aircraft are available. The main advantage of the framework emerges as the local reference space becomes less informative, where the combined use of HoQ relationships, retrieved knowledge, and sequential design decisions provides additional contextual guidance. The framework is therefore best interpreted as a context aware extension of reference based estimation within the ID regime.

\subsection{Out-of-distribution performance}

The UAV evaluation represents a conditional design regime shift rather than simple extrapolation beyond the numerical requirement space. Although UAVs account for only 5 of the 302 aircraft in the reference library, their payload, range, cruise speed, and ceiling remain broadly comparable to those of the manned aircraft population. Their OOD characteristics therefore arise mainly from differences in how these requirements are translated into design variables. Similar numerical requirements can lead to different relationships for MTOW, thrust, wing geometry, and fuselage dimensions when the target follows an unmanned aircraft configuration.

The performance degradation of the data driven method is consistent with this interpretation. Because UAVs are sparsely represented in the reference library, only limited local support is available from genuinely comparable aircraft. At the same time, manned aircraft can remain numerically close in the requirement space while following different requirement-to-design relationships. Numerical similarity therefore does not necessarily imply similarity in the underlying design regime, limiting the reliability of local interpolation under this type of OOD condition.

The lower prediction errors of the proposed framework relative to the data driven method may be attributed to a design process that is not determined by numerical proximity alone. Reference aircraft are considered together with HoQ relationships, retrieved engineering knowledge, and previously determined design variables. The concept description also identifies the target as an unmanned aircraft, providing additional design context that is not explicitly represented in the numerical baseline methods.

The ablation results further support this interpretation. GraphRAG achieved lower prediction errors than No Retrieval for four of the five UAV targets and lower errors than VectorRAG for three targets. Removing the Relation Ranking also led to deterioration across all evaluated OOD metrics. Taken together, these findings suggest that GraphRAG and HoQ play complementary roles in design reasoning. GraphRAG provides engineering knowledge beyond the relationships represented by reference aircraft, while HoQ organizes design decisions according to requirement-to-design relationships. Their contributions become particularly apparent under OOD conditions, where numerical similarity alone is insufficient to characterize the underlying design relationships.

The Raymer based methods provide a different perspective on the same OOD condition. The competitive performance of basic Raymer for selected UAV targets suggests that a shift in the overall requirement-to-design relationship does not necessarily invalidate every individual empirical scaling relationship. Some UAV characteristics may remain consistent with first-order empirical trends derived from conventional aircraft. However, the extreme prediction errors observed for other targets and design variables indicate that the transferability of these empirical relationships is highly dependent on the target configuration.

The refitted Raymer method exhibits a similar limitation. Although recalibration adjusts the model coefficients to the present reference library, it preserves the original functional forms and variable dependencies. Because the reference library is dominated by manned aircraft, the recalibrated relationships remain primarily governed by that population. Consequently, coefficient recalibration alone may be insufficient to accommodate the conditional design regime shift associated with UAV configurations. The competitive Raymer results for selected UAVs therefore suggest partial transferability of individual empirical relationships rather than general applicability across different design regimes.

Overall, the UAV results suggest that OOD performance depends not only on numerical coverage within the reference library but also on the transferability of the underlying requirement-to-design relationships. The observed dependence on reference aircraft reflects a characteristic also recognized in conventional human-led HoQ practices, where design decisions are influenced by the availability and relevance of reference designs. When suitable references are scarce, the proposed framework appears less sensitive to the conditional design regime shift by incorporating engineering knowledge and structured design relationships beyond numerical similarity alone. These findings illustrate the complementary roles of reference data and engineering knowledge in aircraft conceptual design.

\subsection{Prediction Error under Historical Design Context}

\begin{figure*}[!b]
\centering
\includegraphics[width=0.98\linewidth]{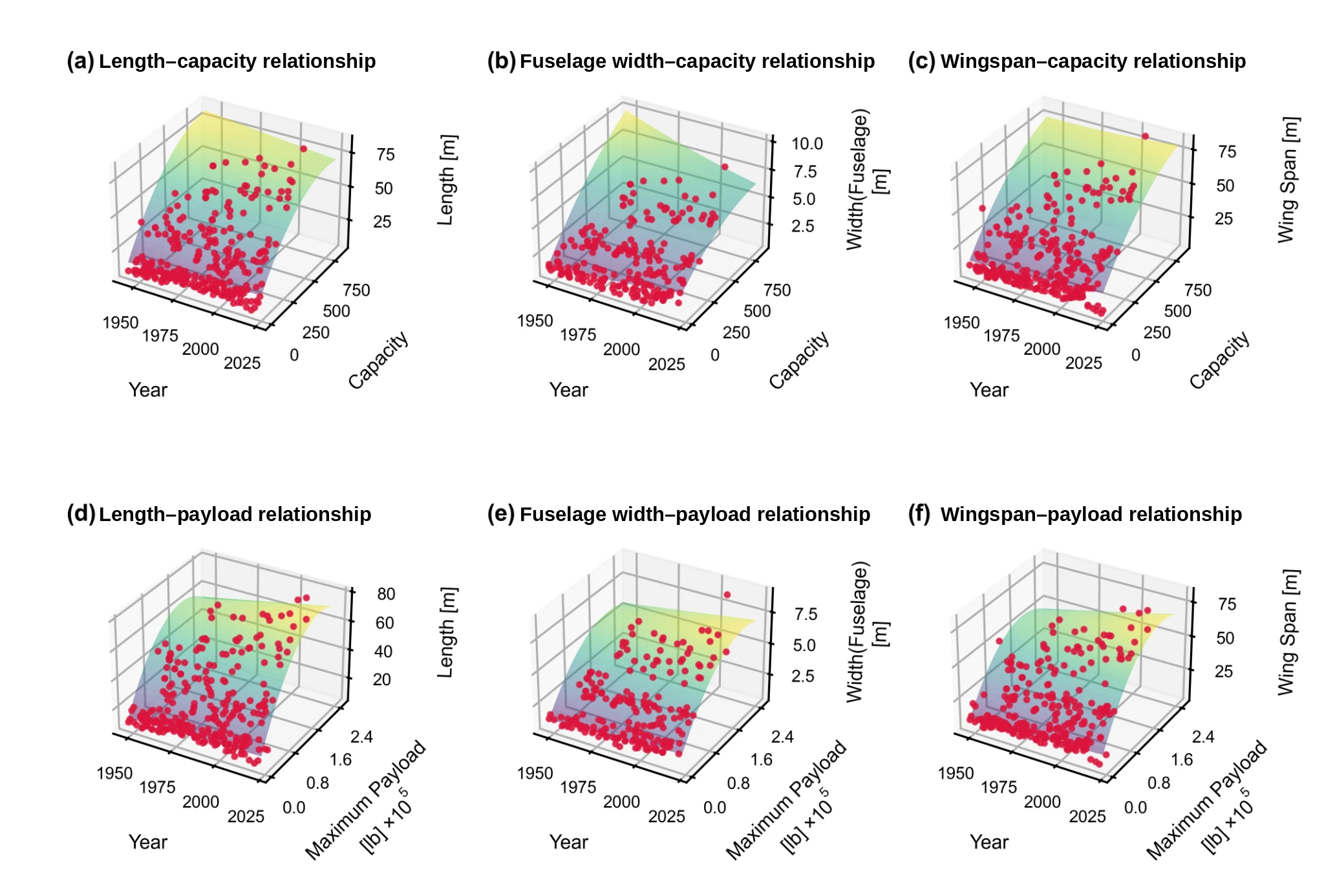}
\caption{Temporal trends in requirement–design variable relationships within the aircraft benchmark dataset. The six plots illustrate how the relationships between aircraft capacity or maximum payload and major geometric design variables exhibit generation-dependent patterns across aircraft development years.}\label{fig:data_dis}
\end{figure*}

Some prediction errors can be attributed to historical shifts in aircraft design relationships, as illustrated in Figure~\ref{fig:data_dis}. The Boeing 747-300 is a representative case. As shown in Table~\ref{tab:description_comparison}, the original prompt primarily described the aircraft's mission and operational role, without specifying its design era or the corresponding technological characteristics. Consequently, the framework tended to interpret the aircraft using design relationships more strongly represented by newer aircraft in the database.

When generation specific information—such as its quad jet configuration, technical background—was added to the prompt, the prediction accuracy improved. This result suggests that the initial error was partly caused by insufficient historical and configuration specific context rather than by a fundamental limitation of the framework.

The trends in Figure~\ref{fig:data_dis} further shows that the joint relationships among aircraft requirements and major design variables vary across aircraft generations. Therefore, explicit information on design era, propulsion architecture, and characteristic aerodynamic constraints can improve the reconstruction of legacy aircraft and reduce errors caused by temporal distribution shift.

\subsection{Effectiveness of the Framework across LLMs}

\begin{table*}[t]
\centering
\caption{Comparison of the two aircraft descriptions with the differing content highlighted.}
\label{tab:description_comparison}

\footnotesize
\setlength{\tabcolsep}{4pt}
\renewcommand{\arraystretch}{1.15}

\begin{tabular}{
p{0.15\textwidth}
p{0.39\textwidth}
p{0.39\textwidth}
}
\hline
& \textbf{Description A} & \textbf{Description B} \\
\hline

\textbf{Mission and operation}
&
It is a long-range wide-body airliner operated by major international carriers on high-capacity intercontinental routes.
&
It is a long-range wide-body airliner operated by major international carriers on high-capacity intercontinental routes.
\\

\hline

\textbf{Configuration}
&
The aircraft operates primarily in three-class configurations on long-haul services.
&
The aircraft operates primarily in three-class configurations on long-haul services.
\\

\hline

\textbf{Additional design information}
&
-\centering
&
The aircraft features a quad-jet configuration reflecting the technological context of its design era. Due to material properties and operational limitations, the aircraft was designed with a relatively low aspect ratio.
\\

\hline
\end{tabular}

\end{table*}

Beyond its application to local LLMs, the effectiveness of the proposed framework was further examined using commercial LLMs. The results in Table~\ref{tab:basic_strict} indicate that the relative benefits of framework integration vary depending on the restrictions imposed on the use of existing aircraft knowledge.

Under the Basic condition, no statistically significant differences were observed between the native LLM and the proposed framework. This may be attributed to the ability of commercial LLMs to recall existing aircraft specifications, potentially masking the additional benefits of the framework. In such cases, accurate predictions do not necessarily reflect the ability to perform independent conceptual design reasoning.

Under the Strict condition, however, the proposed framework achieved a statistically significant prediction error reduction of 23.8\% for ID targets. This suggests that even for commercial LLMs with extensive pre-trained knowledge, structured knowledge retrieval and agent-based design reasoning can provide additional benefits when reliance on existing aircraft specifications is restricted.

For OOD targets, the framework did not demonstrate a statistically significant improvement under either prompting condition. A closer examination of the predictions indicated that the remaining performance limitations were particularly pronounced in mass and propulsion sizing, especially MTOW and thrust, whereas predictions of span, width, length, and height were generally comparable to or more accurate than those of the native LLM.

Analysis of the reasoning logs revealed that the framework occasionally relied on reference aircraft with similar requirements but substantially different sizing characteristics. A representative example was the GJ-11, for which the X-47B was selected as a reference aircraft. Although the two aircraft share similar operational characteristics, their MTOW values in the benchmark dataset differ substantially.

Aircraft design decisions are influenced not only by explicit performance requirements but also by program-specific design priorities, economic considerations, and the industrial and technological context in which development takes place
\citep{wang2009key,holderness2023powering}. Such contextual factors are not necessarily represented in the specified design requirements. Consequently, similar requirements do not necessarily imply similar design solutions, as different aircraft programs may prioritize different aspects of performance and efficiency. The discrepancy observed in the GJ-11 case may therefore
reflect differences in underlying design trade-offs that cannot be fully characterized by the specified requirements alone.

Comparable reference anchoring behavior was observed with both the local and commercial LLMs. Its effect on prediction accuracy, however, may depend on the relevance of the reference aircraft and the extent to which they share the underlying design trade-offs with the target aircraft. The framework also facilitates the interpretation of prediction discrepancies through explicit reference selection and reasoning logs.

Although prompt-based restrictions cannot completely eliminate the influence of pre-trained knowledge, the improvement observed for ID targets suggests that commercial LLMs can benefit from integrating reference aircraft data and engineering knowledge into the design process.

\subsection{Limitation}

Several limitations should be considered when interpreting the present results. First, the benchmark was restricted to aircraft types sufficiently represented in the current knowledge base and reference library. Delta wing, specialized transonic, and supersonic configurations were excluded because they require different aerodynamic assumptions and design relationships. The OOD evaluation was limited to five subsonic UAVs, reflecting the limited availability of sufficiently detailed public data for these aircraft. The representation of recent military aircraft was similarly constrained by the limited availability of publicly accessible design information. Therefore, the OOD results should be interpreted as preliminary evidence of generalization beyond the ID aircraft set rather than as comprehensive validation across the broader UAV design space.

Second, the framework operates on a deliberately compact requirement schema consisting of concept description, aircraft type, capacity, cruise speed, payload, range, and service ceiling. Although these variables capture major mission characteristics, they do not explicitly represent several factors that can strongly influence aircraft design, including propulsion architecture, endurance, field performance, payload packaging, specialized mission equipment, and configuration constraints. The larger errors observed in variables such as MTOW, thrust, and fuselage width for the UAV cases are consistent with this limitation. Extending the requirement representation to include additional mission and configuration information may therefore improve performance when similar numerical requirements correspond to fundamentally different aircraft architectures.

Third, the framework remains dependent on the availability of reference aircraft that are sufficiently similar to the target design. In the ID cases, the presence of comparable reference aircraft contributes substantially to prediction accuracy. As such references become scarce, as in the OOD cases, the HoQ reasoning process plays a greater role in adapting the available information to the target design. Expanding the aircraft library to cover a wider range of design characteristics could further improve prediction accuracy, particularly for OOD targets.

Finally, the present evaluation is limited to generating aircraft design variables from customer requirements. The predicted variables were assessed by comparison with realized aircraft, but this does not verify the feasibility or optimality of the resulting design. Detailed aerodynamic, structural, propulsion, stability, cost, and certification analyses were not considered in the present study. The framework is therefore intended to provide an initial set of aircraft design variables that can be further evaluated and refined through subsequent physics-based and multidisciplinary design analyses.

\section{Conclusion}\label{sec:con}
This study presented a multi-agent framework that uses the House of Quality to translate stakeholder requirements into aircraft conceptual design variables. The framework integrates reference aircraft data, explicit requirement-to-design relationships, and engineering knowledge to structure design decisions that have traditionally relied on designers' expertise. An anonymized LOOCV protocol was established to evaluate requirement-driven design capabilities while limiting information leakage without requiring control over LLM pretraining.

Under ID conditions, the proposed framework achieved a median prediction error of 9.6\%, compared with 11.1\% for the data driven method and 21.3–25.8\% for the Raymer based methods. Its relative advantage became more apparent as closely matched reference aircraft became scarce, suggesting that engineering knowledge and structured design reasoning can complement reference based estimation.

Under OOD conditions, the proposed framework achieved a median prediction error of 43\%, compared with 102\% for the data driven method. Despite considerable overlap in mission requirements between manned and unmanned aircraft, differences in their underlying design relationships limited the applicability of numerical interpolation. The proposed framework demonstrated greater robustness against this design regime shift by interpreting reference aircraft data in conjunction with engineering knowledge and design context.

The ablation studies clarified the complementary roles of individual framework components. The Aircraft Library provided an empirical basis for design estimation, while GraphRAG effectively supported design reasoning by retrieving interconnected engineering knowledge beyond the design relationships directly represented by reference aircraft. The HoQ provided a systematic basis for assessing requirement-to-design relationships and organizing sequential design decisions, while the relation matrix contributed to maintaining the completeness of the resulting design specifications.

The effectiveness of the framework extended beyond the local LLM. When the use of existing aircraft specifications was restricted through prompting, integrating the framework with a commercial LLM reduced ID prediction errors by 23.8\%, demonstrating the additional value of structured engineering design reasoning.

Collectively, these findings indicate that the proposed framework exhibits a dependence on the availability and relevance of reference aircraft, consistent with conventional human-led HoQ practices. The results further clarify how engineering knowledge and structured design relationships can complement reference-based estimation when suitable references are limited.

The principal contribution of this study lies in formalizing the engineering decision process in aircraft conceptual design. By integrating empirical references, engineering knowledge, and explicit design relationships, the proposed framework establishes a systematic, traceable, and reproducible design procedure for translating natural language requirements into quantitative aircraft design specifications with reduced reliance on manual engineering effort.

\section*{Acknowledgement}
This work was supported by grants from the Ministry of Science and ICT (GTL24033-000, N1026002, and No. 2022-0-00986), the Ministry of Trade, Industry and Energy (RS-2025-02317327 and RS-2025-25444634), the Ministry of Oceans and Fisheries (PET0050), and Korea Hydro \& Nuclear Power Co., Ltd. (No. 8-Tech-07). This work was also supported by the National Research Foundation of Korea (NRF) grant funded by the Ministry of Education (RS-2026-25572460).


\begin{thebibliography}{00}

\bibitem[Zhao et al.,(2026)]{zhao2026conceptual}
  X. Zhao, H. Qiao, and S. Deng,
  ``Conceptual Design Methodology for Airbreathing Horizontal Takeoff-and-Landing High-Mach Aircraft,''
  \textit{Journal of Aircraft},
  2026,
  doi: 10.2514/1.C038671.

\bibitem[Panagiotou et al.,(2018)]{panagiotou2018conceptual}
  P. Panagiotou, S. Fotiadis-Karras, and K. Yakinthos,
  ``Conceptual design of a Blended Wing Body MALE UAV,''
  \textit{Aerospace Science and Technology},
  vol. 73,
  pp. 32--47,
  2018,
  doi: 10.1016/j.ast.2017.11.032.

\bibitem[Lee and Yee,(2024)]{lee2024novel}
  D. Lee and K. Yee,
  ``Novel Electric Propulsion System Analysis Method for Electric Vertical Takeoff and Landing Aircraft Conceptual Design,''
  \textit{Journal of Aircraft},
  vol. 61, no. 2,
  pp. 375--391,
  2024,
  doi: 10.2514/1.C037225.

\bibitem[Ugwueze et al.,(2022)]{ugwueze2022mission}
  O. Ugwueze, T. Statheros, N. Horri, M. Innocente, and M. Bromfield,
  ``Investigation of a Mission-Based Sizing Method for Electric VTOL Aircraft Preliminary Design,''
  in \textit{AIAA SciTech 2022 Forum},
  AIAA 2022-1931,
  2022,
  doi: 10.2514/6.2022-1931.

\bibitem[Hang et al.,(2026)]{hang2026mission}
  D. Hang, L. Zhang, W. Xiao, F. Cai, J. Wei,
  S. Liu, J. Cao, H. Zhou, and Z. Ren,
  ``Mission-level comparison of hybrid-electric architectures
  for kerosene- and hydrogen-fueled turboprop aircraft,''
  \textit{Aerospace Science and Technology},
  vol. 179,
  Art. no. 113439,
  2026,
  doi: 10.1016/j.ast.2026.113439.

\bibitem[Sethi and Ahlawat,(2022)]{sethi2022low}
  N. Sethi and S. Ahlawat,
  ``Low-fidelity design optimization and development of a VTOL swarm UAV with an open-source framework,''
  \textit{Array},
  vol. 14,
  Art. no. 100183,
  2022,
  doi: 10.1016/j.array.2022.100183.

\bibitem[Karpuk et al.,(2022)]{karpuk2022}
  S. Karpuk, V. Mosca, C. Liu, and A. Elham,
  ``Development of a Multi-fidelity Design, Analysis, and Optimization Environment for Future Transport Aircraft,''
  in \textit{AIAA SciTech 2022 Forum},
  AIAA Paper 2022-0686,
  2022,
  doi: 10.2514/6.2022-0686.

\bibitem[Hosseini et al.,(2024)]{hosseini2024}
  S. Hosseini, M. A. Vaziry-Zanjany, and H. R. Ovesy,
  ``A Framework for Aircraft Conceptual Design and Multidisciplinary Optimization,''
  \textit{Aerospace},
  vol. 11, no. 4,
  Art. no. 273,
  2024,
  doi: 10.3390/aerospace11040273.

\bibitem[Champasak et al.,(2022)]{champasak2022reliability}
  P. Champasak, N. Panagant, N. Pholdee, G. A. Vio,
  S. Bureerat, B. S. Yildiz, and A. R. Yildiz,
  ``Aircraft conceptual design using metaheuristic-based reliability optimisation,''
  \textit{Aerospace Science and Technology},
  vol. 129,
  Art. no. 107803,
  2022,
  doi: 10.1016/j.ast.2022.107803.

\bibitem[De Marco et al.,(2020)]{demarco2020}
  A. De Marco, M. Di Stasio, P. Della Vecchia,
  V. Trifari, and F. Nicolosi,
  ``Automatic modeling of aircraft external geometries for preliminary design workflows,''
  \textit{Aerospace Science and Technology},
  vol. 98,
  Art. no. 105667,
  2020,
  doi: 10.1016/j.ast.2019.105667.

\bibitem[Wang et al.,(2021)]{wang2021qfd}
  Shiyu Wang, Zhouwei Fan, and Xiongqing Yu,
  ``An application of QFD in aircraft conceptual design,''
  in \textit{Proceedings of the International Conference on Aerospace
  System Science and Engineering 2020},
  Z. Jing and X. Zhan, Eds.,
  Lecture Notes in Electrical Engineering, vol. 680,
  Springer, Singapore,
  pp. 193--216,
  2021.

\bibitem[Guo et al.,(2024)]{guo2024}
  T. Guo, X. Chen, Y. Wang, R. Chang, S. Pei, N. V. Chawla,
  O. Wiest, and X. Zhang,
  ``Large Language Model based Multi-Agents: A Survey of Progress and Challenges,''
  \textit{arXiv preprint arXiv:2402.01680},
  2024,
  doi: 10.48550/arXiv.2402.01680.

\bibitem[Sapkota et al.,(2026)]{sapkota2026}
  Ranjan Sapkota, Konstantinos I. Roumeliotis, and Manoj Karkee,
  ``AI Agents vs. Agentic AI: A conceptual taxonomy, applications and challenges,''
  \textit{Information Fusion},
  vol. 126,
  Art. no. 103599,
  2026.

\bibitem[Gupta et al.,(2024)]{gupta2024}
  S. Gupta, R. Ranjan, and S. N. Singh,
  ``A Comprehensive Survey of Retrieval-Augmented Generation (RAG): Evolution, Current Landscape and Future Directions,''
  \textit{arXiv preprint arXiv:2410.12837},
  2024,
  doi: 10.48550/arXiv.2410.12837.

\bibitem[Zhang et al.,(2025)]{zhang2025}
  Q. Zhang, S. Chen, Y. Bei, Z. Yuan, H. Zhou, Z. Hong,
  H. Chen, Y. Xiao, C. Zhou, J. Dong, Y. Chang, and X. Huang,
  ``A Survey of Graph Retrieval-Augmented Generation for Customized Large Language Models,''
  \textit{arXiv preprint arXiv:2501.13958},
  2025,
  doi: 10.48550/arXiv.2501.13958.

\bibitem[Pan et al.,(2024)]{pan2024}
  S. Pan, L. Luo, Y. Wang, C. Chen, J. Wang, and X. Wu,
  ``Unifying Large Language Models and Knowledge Graphs: A Roadmap,''
  \textit{IEEE Transactions on Knowledge and Data Engineering},
  vol. 36, no. 7,
  pp. 3580--3599,
  2024,
  doi: 10.1109/TKDE.2024.3352100.

\bibitem[Singh et al.,(2025)]{singh2025}
  A. Singh, A. Ehtesham, S. Kumar, and T. T. Khoei,
  ``Agentic Retrieval-Augmented Generation: A Survey on Agentic RAG,''
  \textit{arXiv preprint arXiv:2501.09136},
  2025,
  doi: 10.48550/arXiv.2501.09136.

\bibitem[Da Cruz Silva et al.,(2025)]{dacruz2025}
  E. A. Da Cruz Silva, R. Marsh, H. Yong, A. Sóbester, and S. Middleton,
  ``Retrieval-Augmented Generation and In-Context Prompted Large Language Models in Aircraft Engineering,''
  in \textit{AIAA SciTech 2025 Forum},
  AIAA Paper 2025-0700,
  2025,
  doi: 10.2514/6.2025-0700.

\bibitem[Zheng et al.,(2025)]{zheng2025}
  J. Zheng, J. Lu, W. Liu, Y. Zhu, M. Zhai, et al.,
  ``Aero-RAG: Enhancing Civil Aircraft Requirements Engineering with Integrated RAG and Conversational AI,''
  in \textit{Proceedings of SPIE},
  vol. 13649,
  2025,
  doi: 10.1117/12.3068125.

\bibitem[Fan et al.,(2026)]{fan2026}
  Y. Fan, L. Shi, Y. Sun, and B. Mi,
  ``AirfoilRAG: Retrieval augmented generation framework for airfoil aerodynamic design knowledge discovery and application,''
  \textit{Aerospace Science and Technology},
  vol. 168,
  Art. no. 110933,
  2026,
  doi: 10.1016/j.ast.2025.110933.

\bibitem[Fan et al.,(2026)]{fan2026agent}
  Y. Fan, H. Zhan, M. Zhang, and B. Mi,
  ``AirfoilAgent: Airfoil aerodynamics optimization design via large language model multi-agent collaborations,''
  \textit{Advanced Engineering Informatics},
  vol. 71,
  Art. no. 104246,
  2026,
  doi: 10.1016/j.aei.2025.104246.

\bibitem[Lee et al.,(2025)]{lee2025aero}
  C. Lee, G. Cinar, and J. R. R. A. Martins,
  ``Aerodynamic Design and Optimization via a Specialized Agentic Generative AI Framework,''
  \textit{Preprint},
  2025,
  doi: 10.7302/26722.

\bibitem[Mahfoudhi et al.,(2026)]{mahfoudhi2026}
  S. Mahfoudhi et al.,
  ``Mission-Driven UAV Conceptual Design Using LLM and RAG with Preliminary CFD and Closed-Loop Feasibility Assessment,''
  \textit{Future Internet},
  vol. 18, no. 7,
  Art. no. 360,
  2026,
  doi: 10.3390/fi18070360.

\bibitem[Tong et al.,(2025)]{tong2025}
  Y. Tong, M. Luo, S. Ren, Z. Zhang, C. Xing, and Z. Du,
  ``A rapidly structured aircraft concept design method based on generative artificial intelligence,''
  \textit{Chinese Journal of Aeronautics},
  vol. 38, no. 10,
  Art. no. 103629,
  2025,
  doi: 10.1016/j.cja.2025.103629.

\bibitem[OpenAI,(2025)]{openai2025}
  OpenAI,
  ``gpt-oss-120b \& gpt-oss-20b Model Card,''
  \textit{arXiv preprint arXiv:2508.10925},
  2025,
  doi: 10.48550/arXiv.2508.10925.

\bibitem[Yang et al.,(2026)]{yang2026sql}
  Y.-J. Yang, H.-F. Chang, and P.-A. Chen,
  ``LLM-Based SQL Generation: Prompting, Self-Refinement, and Adaptive Weighted Majority Voting,''
  \textit{arXiv preprint arXiv:2601.17942},
  2026,
  doi: 10.48550/arXiv.2601.17942.

\bibitem[ICAO,(2025)]{icao2025doc}
  International Civil Aviation Organization,
  \textit{Aircraft Type Designators},
  Doc 8643/53, 53rd ed.,
  ICAO, Montreal, 2025.

\bibitem[Edge et al.,(2025)]{edge2025graphrag}
  D. Edge, H. Trinh, N. Cheng, J. Bradley, A. Chao,
  A. Mody, S. Truitt, D. Metropolitansky,
  R. O. Ness, and J. Larson,
  ``From local to global: A Graph RAG approach to query-focused summarization,''
  \textit{arXiv preprint arXiv:2404.16130},
  2025,
  doi: 10.48550/arXiv.2404.16130.

  
\bibitem[Sadraey,(2013)]{sadraey}
  M. H. Sadraey,
  \textit{Aircraft Design: A Systems Engineering Approach},
  1st ed.,
  John Wiley \& Sons,
  2013.

\bibitem[Poznanski et al.,(2025)]{olmocr2}
  J. Poznanski, L. Soldaini, and K. Lo,
  ``olmOCR 2: Unit Test Rewards for Document OCR,''
  \textit{arXiv preprint arXiv:2510.19817},
  2025,
  doi: 10.48550/arXiv.2510.19817.

\bibitem[Sun et al.,(2024)]{sun2024tog}
  J. Sun, C. Xu, L. Tang, S. Wang, C. Lin,
  Y. Gong, L. M. Ni, H.-Y. Shum, and J. Guo,
  ``Think-on-Graph: Deep and responsible reasoning of
  large language model on knowledge graph,''
  in \textit{Proceedings of the International Conference
  on Learning Representations (ICLR)},
  2024.
  
\bibitem[Luo et al.,(2024)]{luo2024rog}
  L. Luo, Y.-F. Li, G. Haffari, and S. Pan,
  ``Reasoning on graphs: Faithful and interpretable
  large language model reasoning,''
  in \textit{Proceedings of the International Conference
  on Learning Representations (ICLR)},
  2024.

\bibitem[McDonald and Gloudemans,(2022)]{mcdonald2022}
  R. A. McDonald and J. R. Gloudemans,
  ``Open Vehicle Sketch Pad: An Open Source Parametric Geometry and Analysis Tool for Conceptual Aircraft Design,''
  in \textit{AIAA SciTech 2022 Forum},
  AIAA Paper 2022-0004,
  2022,
  doi: 10.2514/6.2022-0004.

\bibitem[Wang et al.,(2023)]{wang2023}
  F. Wang, W. Mo, Y. Wang, W. Zhou, and M. Chen,
  ``A Causal View of Entity Bias in (Large) Language Models,''
  in \textit{Findings of the Association for Computational Linguistics: EMNLP 2023},
  pp. 15173--15184,
  Association for Computational Linguistics,
  Singapore,
  2023,
  doi: 10.18653/v1/2023.findings-emnlp.1013.

\bibitem[Sheikhi et al.,(2025)]{sheikhi2025}
  H. Sheikhi, C. Huang, and O. Zaiane,
  ``Improving LLM's Attachment to External Knowledge In Dialogue Generation Tasks Through Entity Anonymization,''
  in \textit{Proceedings of the 14th International Joint Conference on Natural Language Processing and the 4th Conference of the Asia-Pacific Chapter of the Association for Computational Linguistics},
  pp. 472--483,
  2025,
  doi: 10.18653/v1/2025.ijcnlp-short.38.

\bibitem[Chen et al.,(2025)]{chen2025}
  R. Chen, J. Ternasky, A. S. Kwesi, B. Griffin, A. O. Yin,
  Z. Salifu, K. Amoaba, X. Mu, F. Alican, and Y. Ihlamur,
  ``VCBench: Benchmarking LLMs in Venture Capital,''
  \textit{arXiv preprint arXiv:2509.14448},
  2025,
  doi: 10.48550/arXiv.2509.14448.

\bibitem[Raymer,(2018)]{raymer2018}
  D. P. Raymer,
  \textit{Aircraft Design: A Conceptual Approach},
  6th ed.,
  American Institute of Aeronautics and Astronautics,
  2018,
  doi: 10.2514/4.104909.

\bibitem[Basgall et al.,(2020)]{basgall2020}
  B. Basgall, W. Liu, T. Cassady, and W. A. Anemaat,
  ``Aircraft Design Weight Methods Comparison and Improvement,''
  in \textit{AIAA SciTech 2020 Forum},
  AIAA Paper 2020-1259,
  2020,
  doi: 10.2514/6.2020-1259.

\bibitem[Ali and Al-Shamma,(2026)]{ali2026}
  R. Ali and O. Al-Shamma,
  ``Empirical models for light aircraft weight estimation in conceptual design and parametric studies,''
  \textit{The Aeronautical Journal},
  pp. 1--19,
  2026,
  doi: 10.1017/aer.2026.10184.

\bibitem[EASA,(2023)]{easa2023ge90}
  European Union Aviation Safety Agency,
  ``Type-Certificate Data Sheet for GE90 Series Engines,''
  TCDS No. IM.E.002,
  Issue 05,
  5 March 2023.

\bibitem[National Research Council Canada,(2019)]{nrc2019}
  National Research Council Canada,
  ``Global Aerospace Centre for Icing and Environmental Research (GLACIER),''
  Government of Canada,
  2019.

\bibitem[FAA,(2026a)]{faa2026part23}
Federal Aviation Administration,
\textit{Airworthiness Standards: Normal Category Airplanes},
14 CFR Part 23,
U.S. Department of Transportation, 2026.

\bibitem[FAA,(2026b)]{faa2026part25}
Federal Aviation Administration,
\textit{Airworthiness Standards: Transport Category Airplanes},
14 CFR Part 25,
U.S. Department of Transportation, 2026.

\bibitem[Wang,(2009)]{wang2009key}
  G. Wang,
  ``Key parameters and conceptual configuration of unmanned combat aerial vehicle concept,''
  \textit{Chinese Journal of Aeronautics},
  vol. 22, no. 4, pp. 393--400,
  2009,
  doi: 10.1016/S1000-9361(08)60116-8.

\bibitem[Holderness et al.,(2023)]{holderness2023powering}
  A. Holderness, N. Velazquez, J. Phillips, G. Sanders, and C. R. Cook,
  ``Powering proliferation: The global engine market and China's indigenization,''
  Center for Strategic and International Studies (CSIS),
  CSIS Brief,
  21 March 2023.


\end{thebibliography}
\end{document}